\documentclass[11pt]{article}

\usepackage[final]{acl}
\usepackage{times}
\usepackage{latexsym}
\usepackage[T1]{fontenc}
\usepackage[utf8]{inputenc}
\usepackage{inconsolata}

 \usepackage{microtype}
 \usepackage{graphicx}
\usepackage{amsmath}
\usepackage{amssymb}
\usepackage{booktabs}
\usepackage{multirow}
\usepackage{makecell}
\usepackage[table]{xcolor}
\usepackage{tabularx}
\usepackage{array}
\usepackage{adjustbox}

\usepackage{dblfloatfix}
\usepackage{hhline}

\newcommand{\method}{\textsc{CoVeR}}

\usepackage{enumitem}

\title{Weighted Copula-Veto for Robust and Efficient Layer Pruning of Large Language Models}

\author{
  \textbf{Miyeon Kim}\textsuperscript{1} \quad
  \textbf{Yoonseo Chung}\textsuperscript{1} \quad
  \textbf{Richeng Xuan}\textsuperscript{2} \\
  \textbf{Soo Kyung Kim}\textsuperscript{1} \quad
  \textbf{Hyunsoo Cho}\textsuperscript{1} \\
  \textsuperscript{1}Ewha Womans University \\
  \textsuperscript{2}Tencent
}


\begin{document}

\maketitle

\begin{abstract}
    Layer pruning provides direct wall-clock acceleration for Large Language Models (LLMs), but existing methods typically rely on a single evaluation metric—such as loss sensitivity, cosine similarity, or perplexity—to select pruning layers. Our preliminary analysis reveals that these metrics capture complementary structural properties, and their integration is most effective under a conservative \textit{veto} strategy, which safeguards a layer if even a single metric strongly opposes its removal. Building on this foundation, we propose \method~(\textbf{Co}pula-\textbf{Ve}to based \textbf{R}estoration), a framework grounded in the copula function to conservatively safeguard essential representations. Furthermore, \method~reconstructs the excised layer dynamics by training an adaptive low-rank module, integrating residual learning and non-linear activations to ease optimization and ensure expressive power. Validated on LLaMA2 and Qwen3 across 20--60\% sparsity, \method~consistently achieves state-of-the-art or competitive accuracy with $\sim 4\times$ reduction in trainable parameters compared to standard baselines.
\end{abstract}
\section{Introduction}

Real-world deployment of state-of-the-art LLMs ~\citep{touvron2023llama2, yang2025qwen3} is strictly bottlenecked by their colossal parameter scale. To mitigate this, \textit{pruning} has emerged as a prominent compression strategy to remove redundant parameters, generally falling into \textit{unstructured}~\citep{han2015learning, frantar2023sparsegpt, sun2024wanda} and \textit{structured}~\citep{michel2019sixteen, ma2023llmpruner, ashkboos2024slicegpt} categories. Among the latter, \textit{layer pruning} is highly advantageous; removing entire transformer blocks provides direct wall-clock acceleration during inference without further modifications, unlike other methods that often require architectural changes or specialized kernels~\citep{van2023llmsurgeon, frantar2023sparsegpt, zhang2024plug}.

\begin{figure}[t]
\centering
\includegraphics[width=0.99\columnwidth]{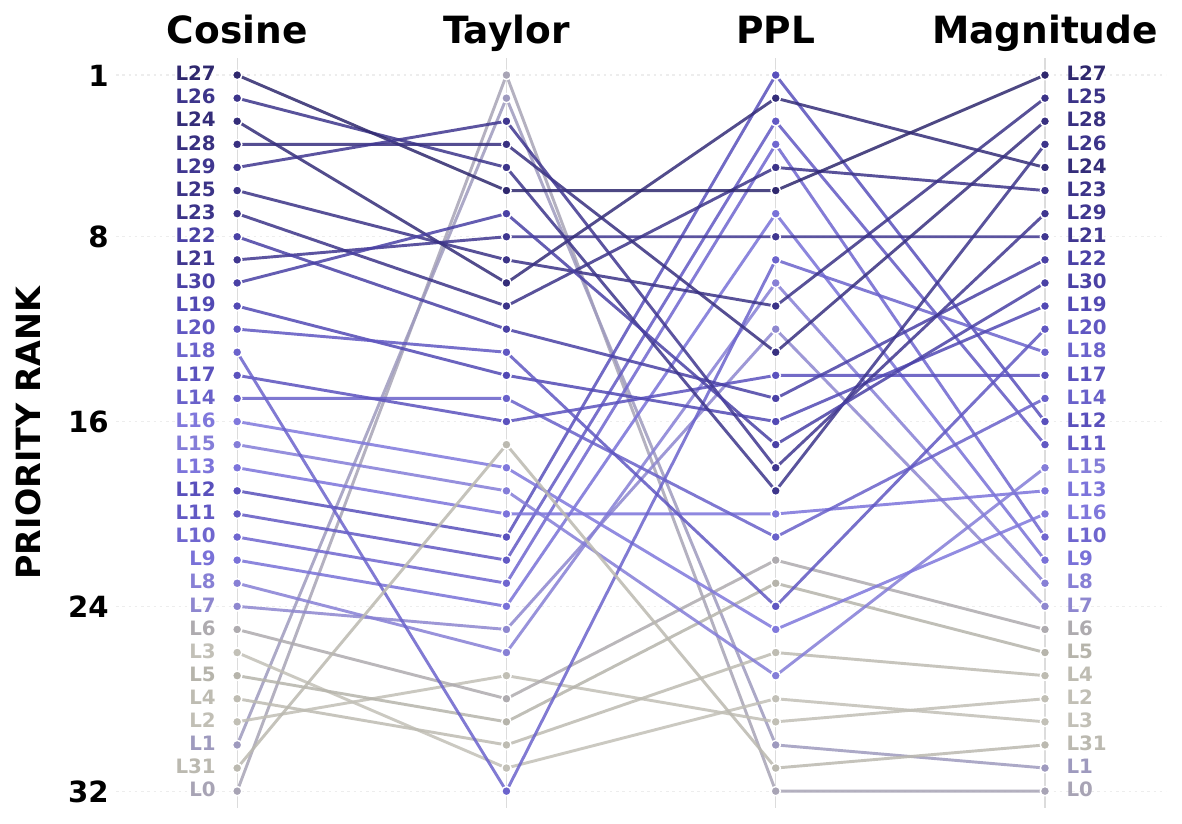}
\caption{Layer selection rankings across four metrics in LLaMA2-7B. Lines connect the same layers across metrics, illustrating how their pruning priority ranks (y-axis) vary across different metrics (x-axis). See Appendix~\ref{sec:appendix_layer_rankings} for further details.}

\label{fig:metric_rank_divergence}
\end{figure}

To identify safely removable layers, various importance metrics have been proposed to evaluate layer contributions from diverse perspectives: cosine similarity~\citep{yao2024llmstreamline, guo2025linearpatch} between adjacent hidden states measures representational redundancy, Taylor-based block importance~\citep{kim2024shortened} estimates gradient-weighted loss sensitivity, and perplexity~\citep{song2024sleb, kim2024shortened} evaluation assesses the impact on language modeling performance. Because these metrics evaluate fundamentally complementary dimensions of the model's capacity, they yield highly divergent layer selection results as illustrated in Figure~\ref{fig:metric_rank_divergence}.

This observation motivates a natural question: can we systematically integrate multiple metrics for more robust layer selection? Our preliminary investigation confirms that multi-metric aggregation indeed yields superior outcomes, but simultaneously reveals that \textit{how} we aggregate matters. 
Specifically, we find that a conservative \textit{veto} approach—which safeguards a layer if even one metric strongly opposes its removal~\citep{roy1991outranking}—yields better aggregation results than a \textit{majority-based} strategy that relies on collective agreement for pruning~\citep{mugnaini2024layer}.

Despite its protective benefits, the strict veto principle is fundamentally limited by its rigidity: it treats all objections equally regardless of metric reliability and discards all information beyond the minimum score. This ignores informational overlap, allowing a redundant, highly correlated veto to hold the same power as a genuinely independent signal. To resolve this, the veto mechanism must be \textit{evidence-weighted}~\citep{kahn2012generative}—dynamically discounting redundant objections from correlated metrics while preserving the protective power of independent veto signals.

Building on this, we propose \method~(\textbf{Co}pula-\textbf{Ve}to based \textbf{R}estoration), which systematically realizes this evidence-weighted veto through the \textit{copula} framework. 
The key intuition is to formulate integration as a safely constrained process: the strongest individual metric drives the pruning priority, strictly bounded by a copula-based veto that filters out correlated objections to preserve only true, independent warnings.
Grounded in Sklar's theorem~\citep{sklar1959fonctions, nelsen2006introduction}, the copula explicitly models the mutual dependence among these auxiliary metrics to automatically discount redundant, highly correlated objections. 
Specifically, the layer evaluation component, \method-Score, establishes the most reliable metric as a primary anchor and dynamically calibrates it using a copula-based veto score derived from the remaining auxiliary metrics. 

\method~further leverages these dependence-aware scores to enable parameter-efficient yet effective restoration~\citep{hu2021lora, houlsby2019parameter}. We introduce a lightweight low-rank module that combines \textit{residual learning}~\citep{he2016resnet} and \textit{non-linear activations} to facilitate optimization and preserve expressive power under a constrained parameter budget. Furthermore, the module adaptively allocates its rank based on reconstruction difficulty estimated from COVER-Score, efficiently utilizing the limited capacity. Together, these designs enable effective restoration with substantially fewer trainable parameters.

We validate \method~on LLaMA2-7B, LLaMA2-13B, and Qwen3-8B across pruning ratios of 20--60\%. Across these configurations, \method~consistently achieves state-of-the-art or competitive accuracy. Its advantage becomes particularly pronounced under aggressive pruning regimes, where avoiding a single critical misstep in layer selection is paramount. Notably, these robust gains are achieved with only 4--5M trainable parameters—up to $\sim 4\times$ reduction on average compared to standard baselines.

\section{Preliminary Analysis}
\label{sec:preliminary}

We conduct a controlled comparison of existing layer importance metrics under identical conditions to examine their agreements, disagreements, and the potential for multi-metric integration.

\subsection{Experimental Setup}
\label{sec:prelim_setup}

Experiments are conducted on Qwen3-8B~\citep{yang2025qwen3} using 128 sequences (2,048 tokens, seed 0) from the WikiText-2 training split for metric computation. Models are evaluated at 20\%, 40\%, and 60\% pruning ratios, reporting average accuracy via \texttt{lm-evaluation-harness}~\citep{eval-harness}. 

\subsection{Layer Importance Metrics}
\label{sec:prelim_metrics}

We compare three metrics from prior layer pruning methods alongside a newly introduced one (detailed formulations in Appendix~\ref{sec:appendix_metrics}):

\begin{itemize}[leftmargin=*, nosep]
    \item \textbf{Cosine Similarity \citep{yao2024llmstreamline, guo2025linearpatch}:} Measures directional similarity between a layer's input and output hidden states. Higher values indicate greater representational redundancy.
    \item \textbf{Taylor-based Block Importance \citep{kim2024shortened}:} Approximates calibration loss sensitivity upon layer removal via weight-gradient products.
    \item \textbf{Iterative Perplexity \citep{song2024sleb}:} Evaluates calibration loss after iteratively removing candidate layers, conditioned on the current pruning state.
    \item \textbf{Magnitude Ratio:} Quantifies the relative scale of the residual update a layer adds to its input. Smaller values imply a safer removal candidate.
\end{itemize}

\subsection{Single-Metric Analysis}
\label{sec:prelim_divergence}

As Figure~\ref{fig:metric_rank_divergence} illustrates, the four metrics assign substantially different pruning priorities—layers such as 0 and 18 shift from highly redundant under one metric to near-critical under another. 
This divergence directly impacts performance (Table~\ref{tab:veto_mean_comparison_qwen3_8b}, top rows): while the Magnitude Ratio achieves the highest accuracy overall, other metrics remain competitive in specific regimes (e.g., Iterative Perplexity at 20\%, Cosine Similarity at 40\% and 60\%). Such partial overlap and disagreement suggests that each metric captures a genuinely informative perspective not fully subsumed by others, raising the possibility that principled integration could surpass any individual metric~\citep{kahn2012generative}.

\begin{table}[t]
\small
\centering
\setlength{\tabcolsep}{4pt}
\renewcommand{\arraystretch}{1.12}

\resizebox{\columnwidth}{!}{%
\begin{tabular}{
>{\centering\arraybackslash}m{0.035\columnwidth}
l
ccc}
\toprule
& \multirow{3}{*}[-0.6ex]{\textbf{Metric}}
& \multicolumn{3}{c}{\textbf{Acc. Avg.}} \\
\cmidrule(lr){3-5}
&
& \multicolumn{3}{c}{\textbf{Ratio} $(\mathbf{L_p}/\mathbf{L_t})$} \\
\cmidrule(lr){3-5}
&
& \textbf{20\%} $(7/36)$
& \textbf{40\%} $(14/36)$
& \textbf{60\%} $(22/36)$ \\
\midrule

\multirow{4}{*}{\rotatebox{90}{\scriptsize Individual}}
& Taylor & 37.51 & 37.49 & 38.24 \\
& PPL    & 58.26 & 44.36 & 37.16 \\
& Cos.   & 55.15 & 45.29 & 39.66 \\
& Mag.   & \underline{58.95} & 45.70 & \underline{40.05} \\
\midrule

\multirow{3}{*}{\rotatebox{90}{\scriptsize Aggregated}}
& Majority (Eq.~\ref{eq:majority}) & 56.78 & 40.81 & 38.67 \\
& Veto (Eq.~\ref{eq:veto})         & 58.26 & \textbf{47.42} & 38.82 \\
& Heuristic (Eq.~\ref{eq:ens})     & \textbf{60.60} & \underline{45.92} & \textbf{40.11} \\
\bottomrule
\end{tabular}%
}
\caption{Accuracy comparison of individual and aggregated layer-selection metrics on Qwen3-8B. $L_p$ and $L_t$ denote the numbers of pruned and total layers, respectively. Detailed task-wise results are provided in Table~\ref{tab:metric_taskwise_qwen3_8b}.}
\vspace{-0.1in}
\label{tab:veto_mean_comparison_qwen3_8b}
\end{table}

\subsection{Aggregating Multiple Metrics}
\label{sec:prelim_aggregation}

Motivated by this complementarity, we explore whether combining all four metrics into a single score can outperform the best individual metric. Since each metric operates on a different scale, we first convert raw scores into rank percentiles:
\begin{equation}
    p_m(\ell) = \frac{\text{rank}_m(\ell) - 1}{N - 1} \in [0, 1],
    \label{eq:rank_percentile}
\end{equation}
where $N$ is the total number of layers, $p_m(\ell) = 1.0$ denotes the highest suitability for removal under metric $m$, and $p_m(\ell) = 0.0$ signifies critical preservation necessity.

We evaluate two aggregation strategies embodying opposing philosophies. \textit{Majority-based} aggregation follows collective agreement via the arithmetic mean:
\begin{equation}
    s_{\text{maj}}(\ell) = \frac{1}{M}\sum_{m=1}^{M} p_m(\ell),
    \label{eq:majority}
\end{equation}
while \textit{veto-based} aggregation conservatively preserves any layer flagged as critical by even a single metric:
\begin{equation}
    s_{\text{veto}}(\ell) = \min_{m} \, p_m(\ell).
    \label{eq:veto}
\end{equation}

As shown in Table~\ref{tab:veto_mean_comparison_qwen3_8b}, the veto strategy consistently outperforms majority-based aggregation, confirming that conservative preservation is more effective than collective agreement. However, neither strategy surpasses the Magnitude Ratio used alone, indicating that naive aggregation is insufficient to fully exploit the complementarity among metrics.

\subsection{Why Does Naive Aggregation Fall Short?}
\label{sec:prelim_challenges}

Despite incorporating the strongest metric (Magnitude Ratio), the basic veto underperforms. This failure stems from two structural flaws of the $\min$ operator:

\paragraph{1. Vulnerability to false veto.} 
The $\min$ operator gives every metric equal veto power, regardless of its accuracy. If three highly reliable metrics agree that a layer is redundant, but one weak metric produces a noisy, low score, the $\min$ operator strictly preserves the layer. 

\paragraph{2. Lack of aggregation synergy.} 
Basic veto fundamentally fails to leverage the multi-metric advantage. The $\min$ operator merely reduces the entire set of metric scores to a single lowest value, discarding all remaining useful information. This makes basic veto structurally incapable of accumulating evidence from multiple independent sources.

\paragraph{Proof of Concept.}
We hypothesize that robust integration should anchor on the most reliable metric as a primary signal and calibrate it with a worst-case penalty from the remaining auxiliary metrics. To validate this, we formulate a heuristic score that takes a convex combination of the primary metric (Magnitude Ratio) and a min-pooling veto over the rest:
\begin{equation}
    s_{\text{ens}}(\ell) = \beta \cdot p_{\text{mag}}(\ell) + (1-\beta) \cdot \min_{m \neq \text{mag}} p_m(\ell)
    \label{eq:ens}
\end{equation}
where we set $\beta = 0.7$. As Table~\ref{tab:veto_mean_comparison_qwen3_8b} shows,  this primary-calibration score surpasses all individual metrics across every pruning ratio and achieves the highest overall accuracy, confirming that integration must explicitly account for the varying predictive power of each source.
While effective, this heuristic remains ad-hoc: the mixing weight $\beta$ requires manual tuning per model and pruning ratio, and the $\min$ operator over the remaining metrics still fails to model inter-metric dependencies, leaving the lack of aggregation synergy unresolved.

\begin{figure*}[t]
\centering
\includegraphics[width=0.99\textwidth]{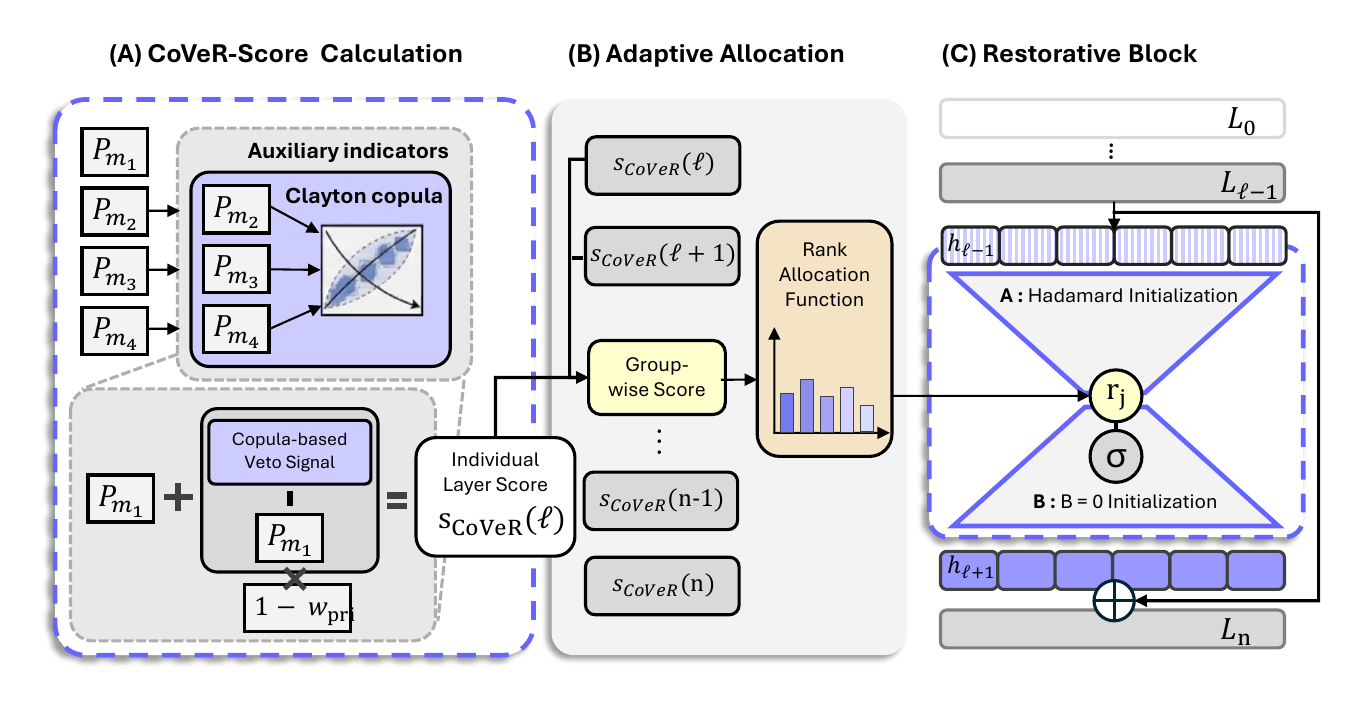}

\caption{Overview of \method. (A) \method\ Score computes a dependence-aware layer importance score by calibrating the primary metric with a copula-based veto signal derived from auxiliary metrics. (B) The resulting scores are aggregated into group-level reconstruction difficulty, which determines the rank allocated to each restoration module. (C) Each module learns a non-linear low-rank residual to recover the dynamics of the pruned transformer blocks.}
\label{fig:method_overview}
\end{figure*}
\section{\method}
\label{sec:method}

To overcome the structural limitations of naive aggregation, we propose \method~ (\textbf{Co}pula-\textbf{Ve}to based \textbf{R}estoration), a unified framework that evaluates multi-metric layer importance.

\subsection{Generalizing Aggregation via the $p$-norm}
\label{sec:method_pnorm}
The majority-based and veto-based aggregations from Section~\ref{sec:prelim_aggregation} are special cases of the power mean family. For rank percentiles $\mathbf{p}(\ell)$:
\begin{equation}
    v_q(\ell) = \left( \frac{1}{M} \sum_{m=1}^{M} p_m(\ell)^{-q} \right)^{-1/q}, \quad q \neq 0
    \label{eq:p_norm}
\end{equation}
Setting $q = -1$ recovers the arithmetic mean from Eq.~\ref{eq:majority}, while $q \to \infty$ converges to the hard veto Eq.~\ref{eq:veto}. The parameter $q$ thus controls the degree of conservatism: smaller values follow collective agreement, while larger values increasingly prioritize the single most critical objection. Intermediate values (e.g., $q=1$, the harmonic mean) introduce a \textbf{soft veto} that penalizes low scores heavily enough to preserve the protective nature, yet prevents a single noisy outlier from overriding consensus.
However, regardless of $q$, the $p$-norm treats all metrics identically and cannot model inter-metric dependencies, leaving reliability asymmetry and aggregation synergy unresolved.

\subsection{Copula-based Aggregation}
\label{sec:method_copula}
Copulas~\citep{sklar1959fonctions, nelsen2006introduction} model the dependence structure among metrics, directly resolving the $p$-norm's inability to distinguish independent signals from correlated echoes. Formally, a copula captures the joint behavior of random variables independently of their marginal distributions. Since our rank percentiles $p_m(\ell)$ are already uniformly distributed on $[0,1]$, they can serve directly as copula inputs. Among the copula family, the Clayton copula is particularly suited for our setting due to its sensitivity to lower-tail dependence, the tendency for metrics to simultaneously flag a layer as critical. With Archimedean generator $\phi(t) = t^{-\theta} - 1$, it yields:

\begin{equation}
    C_\theta(\mathbf{p}(\ell)) = \left( \sum_{m=1}^{M} p_m(\ell)^{-\theta} - M + 1 \right)^{-1/\theta}
    \label{eq:clayton}
\end{equation}

Notably, this shares the functional form of the negative $p$-norm (Eq.~\ref{eq:p_norm}), but with a crucial distinction: $\theta$ is estimated from the observed rank correlation (Kendall's $\tau$) among metrics, making the aggregation behavior data-driven rather than manually specified. For independent metrics ($\theta \to 0$), the copula treats each signal as a separate piece of evidence; for correlated metrics ($\theta \to \infty$), it converges to the $\min$ operator, automatically discounting redundant signals (see Appendix~\ref{sec:appendix_copula}) .

\subsection{\method\ Score}
\label{sec:method_weighted_copula}

We adopt a primary-calibration strategy: designate the most reliable metric as the base signal and calibrate it with a copula-based veto correction from the remaining metrics, following our preliminary findings (Section~\ref{sec:prelim_challenges}).

We first evaluate the standalone reliability $w_m$ of each metric ($\sum_{m=1}^{M} w_m = 1$). The highest-performing metric is explicitly designated as the primary metric:
\begin{equation}
    m^* = \arg\max_{m} w_m, \qquad w_{\mathrm{pri}} = w_{m^*}.
\end{equation}
To construct the veto-based correction, we aggregate the $M{-}1$ auxiliary metrics through the Clayton copula, producing a collective veto signal that accounts for their mutual dependence:
\begin{equation}
    c_{\mathrm{veto}}(\ell)
    =
    \left(
    \sum_{m \neq m^*} p_m(\ell)^{-\theta}
    -
    (M-2)
    \right)^{-1/\theta}
\end{equation}
The final score calibrates the primary ranking with this veto signal:
\begin{equation}
    s_{\text{\method}}(\ell)
    =
    p_{m^*}(\ell) + (1-w_{\mathrm{pri}})\left[c_{\mathrm{veto}}(\ell) - p_{m^*}(\ell)\right]
    \label{eq:copa_score}
\end{equation}
When auxiliary metrics agree with the primary ($c_{\mathrm{veto}} \approx p_{m^*}$), the calibration vanishes; when they collectively flag a layer as critical, the score is shifted accordingly. The weight $w_m$ is obtained via temperature-scaled softmax over each metric's standalone pruning accuracy (See Appendix~\ref{sec:appendix_copa_weight}). \method\ score decouples reliability weighting from the dependence parameter $\theta$, preserving both the primary metric's accuracy and the auxiliary metrics' protective role.

\subsection{\method\ Module}
\label{sec:method_restoration_module}

After pruning, we insert a lightweight adaptive low-rank residual module (\method\ module) into each pruned layer group. During recovery, only these inserted modules are fine-tuned. To maximize efficiency, the modules are designed based on two principles: (1) residual learning to ease optimization, and (2) adaptive low-rank decomposition to reduce parameter count.

Let $G_j$ denote the $j$-th pruned layer group, representing $n$ consecutive layers starting from layer $\ell$. Instead of approximating the full mapping ($X_{\ell}\mapsto X_{\ell+n}$), \method~module learns only the residual update ($\Delta X_{\ell} = X_{\ell+n} - X_{\ell}$) via a low-rank structure:
\begin{equation}
    \Delta X_{\ell} = X_{\ell+n} - X_{\ell} \approx \frac{\alpha_j}{r_j} \sigma(X_{\ell} A_j)B_j
\end{equation}
where $\sigma$ is a non-linear activation function, $A_j \in \mathbb{R}^{d \times r_j}$ and $B_j \in \mathbb{R}^{r_j \times d}$ are trainable projection matrices for a bottleneck rank $r_j \ll d$, and $\alpha_j$ is a scaling factor that controls the magnitude of the residual update, with normalization by $r_j$ keeping the scale stable across different ranks.

\method~module replaces entire transformer blocks, unlike standard LoRA, which acts as an additive update to an existing layer. 
Therefore, we introduce the non-linear activation $\sigma$ to provide sufficient expressive power for modeling the missing non-linear dynamics.

Rather than assigning uniform capacity, we repurpose our \method\ score to adaptively allocate the rank budget $r_j$ based on reconstruction difficulty. Since a larger $s_{\text{\method}}(\ell)$ indicates a safer layer to prune, we define the layer-wise restoration importance as $q(\ell) = 1 - s_{\text{\method}}(\ell)$. The group-level importance is computed as:
\begin{equation}
    Q(G_j) = \lambda \operatorname{mean}_{\ell\in G_j} q(\ell) + (1-\lambda)\max_{\ell\in G_j} q(\ell)
\end{equation}
The mean term captures overall difficulty, while the maximum term prevents the critical loss of highly important individual layers from being diluted. 

Given a total rank budget $R_{\mathrm{total}}$, we allocate the rank for each \method~module as:
\begin{equation}
    r_j = r_{\min} + \mathcal{R}_a \left( (R_{\mathrm{total}}-Nr_{\min}) \frac{Q(G_j)}{\sum_{k=1}^{N}Q(G_k)} \right)
\end{equation}
where $N$ is the number of pruned groups, $r_{\min}$ guarantees a baseline capacity, and $\mathcal{R}_a(\cdot)$ rounds to a hardware-friendly multiple of $a$. 

Finally, to ensure stability at the onset of recovery, \method~module is initialized as an identity mapping ($B_j = 0$). The input projection $A_j$ is actively initialized using Hadamard directions corresponding to the largest channel-wise magnitude mismatches observed on the calibration set (see Appendix~\ref{sec:appendix_module}).

\section{Experiments}

\begin{table*}[t]
\centering
\scriptsize
\setlength{\tabcolsep}{5pt}
\renewcommand{\arraystretch}{1.30}
\providecommand{\AccHeader}[1]{}
\renewcommand{\AccHeader}[1]{\makecell[c]{\rule{0pt}{3.2ex}\textbf{#1}}}
\providecommand{\RatioHeader}{}
\renewcommand{\RatioHeader}{\raisebox{-0.45ex}{\makecell[c]{\textbf{Ratio} \\[-1pt] \((\mathbf{L_p}/\mathbf{L_t})\)}}}
\providecommand{\RatioCell}[2]{}
\renewcommand{\RatioCell}[2]{\makecell[c]{\rule{0pt}{3.4ex}#1 \\[-1pt] (#2)}}
\providecommand{\ZeroRatioCell}{}
\renewcommand{\ZeroRatioCell}{\raisebox{-0.45ex}{\makecell[c]{0\%}}}
\resizebox{\textwidth}{!}{%
\begin{tabular}{c|c|c|c|cccccccc>{\columncolor{gray!12}}c}
\Xhline{1.1pt}
\AccHeader{Model}
& \RatioHeader
& \AccHeader{Method}
& \AccHeader{\#Params}
& \AccHeader{PIQA}
& \AccHeader{WG}
& \AccHeader{HeSw}
& \AccHeader{RACE}
& \AccHeader{WSC}
& \AccHeader{OBQA}
& \AccHeader{MMLU}
& \AccHeader{CoPA}
& \AccHeader{Avg.} \\
\hline
\multirow{16}{*}{\rotatebox{90}{Qwen3-8B}}
& \ZeroRatioCell
& Dense & -- & 77.69 & 67.72 & 74.92 & 41.15 & 83.15 & 41.40 & 72.96 & 85.00 & 68.00 \\
\hhline{~|------------}
& \multirow{5}{*}{\RatioCell{20\%}{7/36}}
& SLEB & $\times$4 (18M) & 66.38 & 55.80 & 49.97 & 30.53 & 64.47 & 32.20 & 23.36 & 71.00 & 49.21 \\
&
& Shortened LLaMA & $\times$4 (18M) & \underline{69.59} & 65.59 & \underline{62.78} & \underline{36.84} & 77.66 & \underline{34.00} & 67.28 & 77.00 & 61.34 \\
&
& LLM-Streamline & $\times$39 (193M) & 64.64 & \underline{65.90} & 56.60 & 36.46 & \textbf{79.12} & 33.60 & \textbf{72.74} & 74.00 & 60.38 \\
&
& Linear Patch & $\times$3 (17M) & 68.77 & 65.04 & 62.41 & 36.65 & \underline{78.39} & 31.80 & \underline{72.71} & \underline{78.00} & \underline{61.72} \\
&
& \cellcolor{orange!12}\textbf{\method}
& \cellcolor{orange!12}$\times$1 (5M)
& \cellcolor{orange!12}\textbf{71.76}
& \cellcolor{orange!12}\textbf{67.80}
& \cellcolor{orange!12}\textbf{66.48}
& \cellcolor{orange!12}\textbf{38.56}
& \cellcolor{orange!12}77.29
& \cellcolor{orange!12}\textbf{37.00}
& \cellcolor{orange!12}71.34
& \cellcolor{orange!12}\textbf{80.00}
& \textbf{63.78} \\
\hhline{~|------------}
& \multirow{5}{*}{\RatioCell{40\%}{14/36}}
& SLEB & $\times$2 (13M) & 60.50 & 50.51 & 37.41 & 27.18 & 55.31 & 28.80 & \underline{24.75} & 65.00 & 43.68 \\
&
& Shortened LLaMA & $\times$2 (13M) & 63.28 & \textbf{58.33} & 42.63 & 31.00 & \underline{65.93} & 29.00 & 23.27 & \underline{70.00} & 47.93 \\
&
& LLM-Streamline & $\times$48 (193M) & 60.61 & 51.93 & 35.48 & 25.17 & 63.00 & 26.40 & 22.94 & 57.00 & 42.82 \\
&
& Linear Patch & $\times$4 (17M) & \textbf{66.92} & 50.59 & \underline{47.66} & \underline{31.58} & 62.27 & \textbf{32.60} & 24.11 & 69.00 & \underline{48.09} \\
&
& \cellcolor{orange!12}\textbf{\method}
& \cellcolor{orange!12}$\times$1 (4M)
& \cellcolor{orange!12}\underline{64.80}
& \cellcolor{orange!12}\underline{57.30}
& \cellcolor{orange!12}\textbf{52.89}
& \cellcolor{orange!12}\textbf{33.11}
& \cellcolor{orange!12}\textbf{72.53}
& \cellcolor{orange!12}\underline{31.80}
& \cellcolor{orange!12}\textbf{55.75}
& \cellcolor{orange!12}\textbf{72.00}
& \textbf{55.02} \\
\hhline{~|------------}
& \multirow{5}{*}{\RatioCell{60\%}{22/36}}
& SLEB & $\times$2 (8M) & 56.64 & \underline{51.46} & 28.69 & 21.91 & 50.55 & 27.40 & \textbf{26.16} & 60.00 & 40.35 \\
&
& Shortened LLaMA & $\times$2 (8M) & \textbf{57.67} & 49.33 & 31.35 & \textbf{26.41} & 53.48 & 25.20 & \underline{23.90} & \textbf{62.00} & \underline{41.17} \\
&
& LLM-Streamline & $\times$39 (193M) & 56.96 & 50.75 & 30.28 & 24.21 & 55.31 & 26.20 & 22.87 & \underline{61.00} & 40.95 \\
&
& Linear Patch & $\times$3 (17M) & \underline{57.45} & 48.38 & \underline{31.36} & \underline{25.93} & \underline{55.68} & \underline{27.60} & 23.10 & 57.00 & 40.81 \\
&
& \cellcolor{orange!12}\textbf{\method}
& \cellcolor{orange!12}$\times$1 (5M)
& \cellcolor{orange!12}56.47
& \cellcolor{orange!12}\textbf{51.85}
& \cellcolor{orange!12}\textbf{34.88}
& \cellcolor{orange!12}24.98
& \cellcolor{orange!12}\textbf{60.44}
& \cellcolor{orange!12}\textbf{28.80}
& \cellcolor{orange!12}23.05
& \cellcolor{orange!12}59.00
& \textbf{42.43} \\
\Xhline{1.1pt}
\end{tabular}%
}

\caption{Post-recovery accuracy comparison on Qwen3-8B. $L_p$ and $L_t$ denote the numbers of pruned and total layers, respectively.}
\label{tab:main_results_qwen3_8b}
\end{table*}

    \subsection{Setup}
        \paragraph{Models and Pruning Ratios.}
        We evaluate 20\%, 40\%, and 60\% layer pruning on LLaMA-2-7B, LLaMA-2-13B~\citep{touvron2023llama2}, and Qwen3-8B~\citep{yang2025qwen3}. 
        The number of removed layers for each model is reported in the corresponding result tables.
        \paragraph{Data.}
        To compute layer selection metrics, we use 128 sequences sampled from the WikiText-2 training split. 
        Each sequence contains 2,048 tokens, and the sampling seed is fixed to 0 for the main experiments (see Appendix~\ref{app:seed_robustness} for additional random-seed analysis). 
        For recovery training, we use a separate set of 5,000 sequences sampled from the same WikiText-2 training split, unless otherwise specified. 
        The sequence length is set to 2,048, and the sampling seed is fixed to 2.
        \paragraph{Baselines.}
        We compare \method\ with other baselines including SLEB~\citep{song2024sleb}, Shortened LLaMA \citep{kim2024shortened}, LLM-Streamline \citep{yao2024llmstreamline}, and LinearPatch \citep{guo2025linearpatch}.
        For each baseline, layer selection follows the calibration data setting used in the original paper; detailed baseline settings are provided in Appendix~\ref{sec:appendix_baseline_selection_data}.
        \paragraph{Benchmarks.}
        We evaluate downstream performance with lm-evaluation-harness~\citep{eval-harness} on 8 tasks: PIQA~\citep{bisk2020piqa}, WinoGrande~\citep{sakaguchi2019winogrande}, HellaSwag~\citep{zellers2019hellaswag}, RACE~\citep{lai2017race}, WSC273~\citep{morgenstern2015winograd}, OpenBookQA~\citep{mihaylov2018openbookqa}, MMLU~\citep{hendrycks2021mmlu}, and CoPA~\citep{roemmele2011choice}. 
        We report the average accuracy across these tasks as Acc Avg.
        \paragraph{Implementation Details.}
        The training objective is defined as the sum of teacher-student output-logit KL divergence~\citep{kullback1951information} and hidden-state cosine embedding loss:
        \[
        \mathcal{L}
        =
        \mathcal{L}_{\mathrm{KL}}
        +
        \mathcal{L}_{\mathrm{COS}} .
        \]
        For \method~module, we fix the total rank budget to $R=512$ and set the score mixing coefficient for adaptive rank allocation to $\lambda=0.7$ (see Appendix~\ref{app:sensitivity} for mixing coefficient sensitivity analysis).

\begin{table*}[t]
\centering
\scriptsize
\setlength{\tabcolsep}{5pt}
\renewcommand{\arraystretch}{1.20}
\providecommand{\AccHeader}[1]{}
\renewcommand{\AccHeader}[1]{\makecell[c]{\rule{0pt}{3.2ex}\textbf{#1}}}
\providecommand{\RatioHeader}{}
\renewcommand{\RatioHeader}{\raisebox{-0.45ex}{\makecell[c]{\textbf{Ratio} \\[-1pt] \((\mathbf{L_p}/\mathbf{L_t})\)}}}
\providecommand{\RatioCell}[2]{}
\renewcommand{\RatioCell}[2]{\makecell[c]{\rule{0pt}{3.4ex}#1 \\[-1pt] (#2)}}
\providecommand{\ZeroRatioCell}{}
\renewcommand{\ZeroRatioCell}{\raisebox{-0.45ex}{\makecell[c]{0\%}}}
\resizebox{\textwidth}{!}{%
\begin{tabular}{c|c|c|c|ccccccccc}
\Xhline{1.1pt}
\AccHeader{Model}
& \RatioHeader
& \AccHeader{Method}
& \AccHeader{\#Params}
& \AccHeader{PIQA}
& \AccHeader{WG}
& \AccHeader{HeSw}
& \AccHeader{RACE}
& \AccHeader{WSC}
& \AccHeader{OBQA}
& \AccHeader{MMLU}
& \AccHeader{CoPA}
& \cellcolor{gray!12}\AccHeader{Avg.} \\
\hline
\multirow{16}{*}{\rotatebox{90}{LLaMA2-7B}}
& \ZeroRatioCell
& Dense & -- & 79.05 & 69.06 & 75.97 & 39.62 & 80.22 & 44.20 & 41.90 & 87.00 & \cellcolor{gray!12}64.63 \\
\hhline{~|------------}
& \multirow{5}{*}{\RatioCell{20\%}{7/32}}
& SLEB & $\times$4 (16M) & \textbf{74.16} & 58.33 & 64.88 & 34.07 & 74.73 & \underline{38.20} & 25.92 & 80.00 & \cellcolor{gray!12}56.29 \\
&
& Shortened LLaMA & $\times$4 (16M) & 71.71 & 66.14 & 68.60 & 37.32 & 75.09 & \textbf{38.60} & 24.38 & \underline{85.00} & \cellcolor{gray!12}58.36 \\
&
& LLM-Streamline & $\times$50 (202M) & 71.49 & \textbf{67.72} & 66.57 & \textbf{38.95} & \textbf{82.42} & \textbf{38.60} & \textbf{34.70} & 84.00 & \cellcolor{gray!12}\underline{60.56} \\
&
& Linear Patch & $\times$4 (16M) & 72.63 & 66.93 & \textbf{69.73} & \underline{38.18} & \underline{82.05} & \underline{38.20} & \underline{33.38} & 84.00 & \cellcolor{gray!12}\textbf{60.64} \\
&
& \cellcolor{orange!12}\textbf{\method}
& \cellcolor{orange!12}$\times$1 (4M)
& \cellcolor{orange!12}\underline{73.50}
& \cellcolor{orange!12}\underline{67.56}
& \cellcolor{orange!12}\underline{69.57}
& \cellcolor{orange!12}37.80
& \cellcolor{orange!12}81.32
& \cellcolor{orange!12}36.60
& \cellcolor{orange!12}30.97
& \cellcolor{orange!12}\textbf{86.00}
& \cellcolor{gray!12}60.42 \\
\hhline{~|------------}
& \multirow{5}{*}{\RatioCell{40\%}{13/32}}
& SLEB & $\times$3 (12M) & \textbf{67.52} & 54.30 & 48.62 & 32.15 & 60.81 & \textbf{35.00} & 24.74 & \underline{76.00} & \cellcolor{gray!12}49.89 \\
&
& Shortened LLaMA & $\times$3 (12M) & 63.17 & 63.69 & 51.03 & 34.07 & 73.26 & 31.00 & 33.81 & \underline{76.00} & \cellcolor{gray!12}53.25 \\
&
& LLM-Streamline & $\times$50 (202M) & 61.92 & 62.43 & 49.04 & \underline{34.16} & 75.09 & 32.80 & 31.44 & 72.00 & \cellcolor{gray!12}52.36 \\
&
& Linear Patch & $\times$4 (16M) & 63.55 & \textbf{65.75} & \textbf{58.82} & 33.21 & \underline{78.39} & 30.60 & \underline{33.86} & \textbf{79.00} & \cellcolor{gray!12}\underline{55.40} \\
&
& \cellcolor{orange!12}\textbf{\method}
& \cellcolor{orange!12}$\times$1 (5M)
& \cellcolor{orange!12}\underline{64.85}
& \cellcolor{orange!12}\underline{64.64}
& \cellcolor{orange!12}\underline{56.82}
& \cellcolor{orange!12}\textbf{34.64}
& \cellcolor{orange!12}\textbf{79.12}
& \cellcolor{orange!12}\underline{33.00}
& \cellcolor{orange!12}\textbf{38.29}
& \cellcolor{orange!12}\underline{76.00}
& \cellcolor{gray!12}\textbf{55.92} \\
\hhline{~|------------}
& \multirow{5}{*}{\RatioCell{60\%}{19/32}}
& SLEB & $\times$2 (8M) & \textbf{60.94} & 52.33 & 35.89 & \textbf{27.75} & 54.21 & \textbf{29.20} & \textbf{25.94} & 65.00 & \cellcolor{gray!12}43.91 \\
&
& Shortened LLaMA & $\times$2 (8M) & 57.24 & 52.25 & 33.53 & 25.93 & 53.48 & 26.80 & \underline{23.37} & \underline{70.00} & \cellcolor{gray!12}42.83 \\
&
& LLM-Streamline & $\times$50 (202M) & \underline{58.49} & 51.78 & 31.96 & \underline{26.41} & 53.85 & 26.40 & 23.06 & 62.00 & \cellcolor{gray!12}41.74 \\
&
& Linear Patch & $\times$4 (16M) & 57.34 & \underline{54.14} & \underline{38.65} & 26.22 & \underline{61.90} & 27.00 & 23.00 & 67.00 & \cellcolor{gray!12}\underline{44.41} \\
&
& \cellcolor{orange!12}\textbf{\method}
& \cellcolor{orange!12}$\times$1 (4M)
& \cellcolor{orange!12}55.82
& \cellcolor{orange!12}\textbf{54.30}
& \cellcolor{orange!12}\textbf{40.03}
& \cellcolor{orange!12}25.74
& \cellcolor{orange!12}\textbf{63.74}
& \cellcolor{orange!12}\underline{27.40}
& \cellcolor{orange!12}23.13
& \cellcolor{orange!12}\textbf{71.00}
& \cellcolor{gray!12}\textbf{45.15} \\
\hline
\multirow{16}{*}{\rotatebox{90}{LLaMA2-13B}}
& \ZeroRatioCell
& Dense & -- & 80.52 & 72.30 & 79.38 & 40.48 & 86.81 & 45.40 & 52.09 & 91.00 & \cellcolor{gray!12}68.50 \\
\hhline{~|------------}
& \multirow{5}{*}{\RatioCell{20\%}{8/40}}
& SLEB & $\times$5 (25M) & \textbf{76.99} & 64.80 & 72.68 & 37.99 & 81.32 & 41.00 & 31.06 & 86.00 & \cellcolor{gray!12}61.48 \\
&
& Shortened LLaMA & $\times$5 (25M) & 76.55 & \underline{71.59} & \textbf{75.22} & \underline{39.33} & 84.98 & \textbf{44.20} & 50.14 & 87.00 & \cellcolor{gray!12}\underline{66.13} \\
&
& LLM-Streamline & $\times$63 (317M) & 74.54 & 71.19 & 72.47 & 38.85 & 84.62 & \underline{42.20} & \underline{51.91} & \textbf{92.00} & \cellcolor{gray!12}65.97 \\
&
& Linear Patch & $\times$5 (26M) & 76.61 & 70.48 & \underline{74.87} & 39.23 & \underline{85.35} & 41.00 & 51.73 & \underline{88.00} & \cellcolor{gray!12}65.91 \\
&
& \cellcolor{orange!12}\textbf{\method}
& \cellcolor{orange!12}$\times$1 (5M)
& \cellcolor{orange!12}\underline{76.66}
& \cellcolor{orange!12}\textbf{72.38}
& \cellcolor{orange!12}74.76
& \cellcolor{orange!12}\textbf{40.67}
& \cellcolor{orange!12}\textbf{86.45}
& \cellcolor{orange!12}41.60
& \cellcolor{orange!12}\textbf{51.94}
& \cellcolor{orange!12}86.00
& \cellcolor{gray!12}\textbf{66.31} \\
\hhline{~|------------}
& \multirow{5}{*}{\RatioCell{40\%}{16/40}}
& SLEB & $\times$4 (19M) & \textbf{72.14} & 61.72 & 60.43 & 34.55 & 73.99 & \textbf{37.00} & 24.62 & 80.00 & \cellcolor{gray!12}55.56 \\
&
& Shortened LLaMA & $\times$4 (19M) & \underline{69.42} & \underline{67.72} & 63.24 & \underline{35.69} & 74.73 & \textbf{37.00} & \underline{51.01} & \textbf{85.00} & \cellcolor{gray!12}\textbf{60.48} \\
&
& LLM-Streamline & $\times$63 (317M) & 65.29 & \textbf{68.67} & 55.78 & 35.50 & \textbf{78.75} & \underline{34.40} & 50.72 & 79.00 & \cellcolor{gray!12}58.51 \\
&
& Linear Patch & $\times$5 (26M) & 68.50 & 67.01 & \textbf{66.32} & 35.02 & \textbf{78.75} & 33.80 & 50.60 & \underline{82.00} & \cellcolor{gray!12}\underline{60.25} \\
&
& \cellcolor{orange!12}\textbf{\method}
& \cellcolor{orange!12}$\times$1 (5M)
& \cellcolor{orange!12}67.95
& \cellcolor{orange!12}\underline{67.72}
& \cellcolor{orange!12}\underline{64.70}
& \cellcolor{orange!12}\textbf{36.27}
& \cellcolor{orange!12}\underline{76.56}
& \cellcolor{orange!12}34.20
& \cellcolor{orange!12}\textbf{51.18}
& \cellcolor{orange!12}\underline{82.00}
& \cellcolor{gray!12}60.07 \\
\hhline{~|------------}
& \multirow{5}{*}{\RatioCell{60\%}{24/40}}
& SLEB & $\times$3 (16M) & \textbf{63.44} & 52.72 & 39.94 & 28.61 & 57.51 & \textbf{31.20} & 22.96 & \textbf{72.00} & \cellcolor{gray!12}46.05 \\
&
& Shortened LLaMA & $\times$3 (13M) & 59.68 & 56.59 & 42.08 & 29.67 & 60.44 & 30.00 & \underline{23.30} & \underline{71.00} & \cellcolor{gray!12}46.60 \\
&
& LLM-Streamline & $\times$63 (317M) & 53.86 & 52.41 & 28.90 & 24.88 & 59.34 & 26.80 & 23.14 & 60.00 & \cellcolor{gray!12}41.17 \\
&
& Linear Patch & $\times$5 (26M) & 60.45 & \textbf{62.59} & \underline{47.55} & \textbf{30.43} & \textbf{68.86} & 28.00 & 23.00 & \underline{71.00} & \cellcolor{gray!12}\underline{48.99} \\
&
& \cellcolor{orange!12}\textbf{\method}
& \cellcolor{orange!12}$\times$1 (6M)
& \cellcolor{orange!12}\underline{61.21}
& \cellcolor{orange!12}\underline{60.85}
& \cellcolor{orange!12}\textbf{49.69}
& \cellcolor{orange!12}\underline{30.33}
& \cellcolor{orange!12}\underline{64.84}
& \cellcolor{orange!12}\underline{30.40}
& \cellcolor{orange!12}\textbf{23.44}
& \cellcolor{orange!12}\textbf{72.00}
& \cellcolor{gray!12}\textbf{49.10} \\
\Xhline{1.1pt}
\end{tabular}%
}

\caption{Post-recovery accuracy comparison on LLaMA2-7B and LLaMA2-13B. $L_p$ and $L_t$ denote the numbers of pruned and total layers, respectively.}
\label{tab:main_results_llama2}
\end{table*}

    \subsection{Main Results}
        \label{sec:main_results}
        Table~\ref{tab:main_results_qwen3_8b} and \ref{tab:main_results_llama2} presents the post-recovery accuracy across various model architectures and pruning ratios. Overall, \method~demonstrates consistent state-of-the-art performance, achieving the highest average accuracy in 7 out of the 9 experimental settings. 
        Notably, \method~accomplishes these results with extreme parameter efficiency, requiring only 4--5M additional trainable parameters, representing a $\sim 4\times$ reduction compared to standard baselines like Linear Patch and SLEB, and up to a $60\times$ reduction against LLM-Streamline. 
        The architectural advantage of \method~becomes particularly pronounced under aggressive pruning ratios. At 40\% pruning on Qwen3-8B, \method~achieves best average accuracy, outperforming the strongest baseline (Linear Patch) by large margin. This trend persists at the 60\% ratio, where \method~attains the best accuracy across all three backbones. As the pruning ratio grows, the tolerance for incorrectly discarding essential layers effectively vanishes. Our copula-based veto directly addresses this extreme sensitivity: it automatically safeguards any representation supported by independent metric evidence, significantly reducing the risk of critical network dynamics.

\begin{table}[t]
\centering
\scriptsize
\setlength{\tabcolsep}{4pt}
\renewcommand{\arraystretch}{1.20}

\newcommand{\RatioSubHeader}[1]{\makecell[c]{\rule{0pt}{3.0ex}\textbf{#1}}}

\resizebox{\columnwidth}{!}{%
\begin{tabular}{c|cc|cc|cc}
\Xhline{1.1pt}
\multirow{2}{*}{\textbf{Method}}
& \multicolumn{2}{c|}{\textbf{LLaMA2-7B}}
& \multicolumn{2}{c|}{\textbf{LLaMA2-13B}}
& \multicolumn{2}{c}{\textbf{Qwen3-8B}} \\
\cline{2-7}
& \RatioSubHeader{40\%}
& \RatioSubHeader{60\%}
& \RatioSubHeader{40\%}
& \RatioSubHeader{60\%}
& \RatioSubHeader{40\%}
& \RatioSubHeader{60\%} \\
\hline

SLEB
& 45.99 & 38.45
& 53.19 & 42.44
& 38.70 & 38.38 \\

Shortened LLaMA
& \underline{46.83} & \underline{40.77}
& \textbf{55.32} & 43.17
& 43.95 & 37.76 \\

LLM-Streamline
& \underline{46.83} & 38.45
& \underline{54.63} & 40.51
& 41.95 & 38.44 \\

Linear Patch
& \textbf{49.00} & 38.45
& 54.32 & \underline{43.51}
& 42.04 & 38.68 \\

Magnitude (Ours)
& \textbf{49.00} & 40.40
& 51.76 & \underline{43.51}
& \textbf{46.53} & \textbf{39.79} \\

\rowcolor{orange!12}
\textbf{\method}
& \textbf{49.00} & \textbf{41.41}
& \textbf{55.32} & \textbf{43.96}
& \underline{45.48} & \underline{39.33} \\

\Xhline{1.1pt}
\end{tabular}%
}

\caption{Post-pruning average accuracy comparison across layer selection methods. Detailed results are provided in Appendix~\ref{sec:appendix_post_pruning}.}
\label{tab:main_results_summary_post-pruning}
\end{table}

\begin{table*}[t]
\centering
\scriptsize
\setlength{\tabcolsep}{4pt}
\renewcommand{\arraystretch}{1.25}

\providecommand{\GapValue}[2]{}
\renewcommand{\GapValue}[2]{%
\ensuremath{#1 \pm #2}}

\providecommand{\GapBest}[2]{}
\renewcommand{\GapBest}[2]{%
\ensuremath{\mathbf{#1} \pm #2}}

\providecommand{\GapSecond}[2]{}
\renewcommand{\GapSecond}[2]{%
\ensuremath{\underline{#1} \pm #2}}

\begin{tabularx}{\textwidth}{
l|
*{2}{>{\centering\arraybackslash}X}|
*{2}{>{\centering\arraybackslash}X}|
*{2}{>{\centering\arraybackslash}X}
}
\Xhline{1.6pt}

\multirow{2}{*}{\textbf{Method}}
& \multicolumn{2}{c|}{\textbf{LLaMA2-7B}}
& \multicolumn{2}{c|}{\textbf{LLaMA2-13B}}
& \multicolumn{2}{c}{\textbf{Qwen3-8B}} \\
\cline{2-7}

& \textbf{40\%}
& \textbf{60\%}
& \textbf{40\%}
& \textbf{60\%}
& \textbf{40\%}
& \textbf{60\%} \\
\hline

SLEB
& \GapValue{4.03}{4.11}
& \GapValue{3.81}{4.01}
& \GapValue{4.74}{6.87}
& \GapValue{1.98}{2.08}
& \GapValue{9.04}{5.38}
& \GapValue{2.10}{1.80} \\

Shortened LLaMA
& \GapSecond{3.19}{3.34}
& \GapSecond{1.49}{1.32}
& \GapBest{2.61}{1.93}
& \GapValue{1.25}{0.90}
& \GapValue{3.79}{3.75}
& \GapValue{2.72}{2.46} \\

LLM-Streamline
& \GapSecond{3.19}{3.34}
& \GapValue{3.81}{4.01}
& \GapSecond{3.30}{2.64}
& \GapValue{3.91}{1.63}
& \GapValue{5.79}{4.00}
& \GapValue{2.04}{0.86} \\

Linear Patch
& \GapBest{1.02}{1.70}
& \GapValue{3.81}{4.01}
& \GapBest{2.61}{1.93}
& \GapSecond{0.90}{0.82}
& \GapValue{5.70}{4.10}
& \GapValue{2.68}{2.54} \\

Magnitude (Ours)
& \GapBest{1.02}{1.70}
& \GapValue{1.86}{2.55}
& \GapValue{6.17}{3.15}
& \GapSecond{0.90}{0.82}
& \GapBest{1.21}{1.20}
& \GapBest{0.69}{0.76} \\

\rowcolor{orange!12}
\textbf{\method}
& \GapBest{1.02}{1.70}
& \GapBest{0.84}{0.99}
& \GapBest{2.61}{1.93}
& \GapBest{0.45}{0.46}
& \GapSecond{2.25}{3.88}
& \GapSecond{1.15}{0.99} \\

\Xhline{1.6pt}
\end{tabularx}

\caption{
Benchmark-wise accuracy gaps to the best-performing
layer selection method. Results are reported as
mean $\pm$ standard deviation across eight downstream
benchmarks in percentage points (lower is better). Detailed results are
provided in Appendix~\ref{sec:appendix_post_pruning}.
}
\label{tab:robustness_gap_summary}
\end{table*}

\section{Analysis}
    \subsection{Layer Selection and Recoverability}
        \label{sec:analysis_layer_selection}
        Table~\ref{tab:main_results_summary_post-pruning} reports the post-pruning accuracy before any recovery module is applied. \method\ Score achieves the best or tied-best accuracy across all configurations, confirming that multi-metric integration generally yields superior layer selection even without recovery.
        Although Magnitude Ratio slightly outperforms
        \method\ Score on Qwen3-8B at 40\% and 60\% pruning,
        \method\ Score maintains relatively small accuracy
        gaps to the best-performing method on individual
        benchmarks, even when it does not achieve the
        highest average accuracy. As shown in
        Table~\ref{tab:robustness_gap_summary},
        \method\ Score achieves the lowest or second-lowest
        mean gap across all evaluated configurations.
        For instance, on LLaMA2-13B, the mean gap of
        Magnitude Ratio ranges from 0.78 to 6.17 percentage
        points across pruning ratios, whereas that of
        \method\ Score ranges from 0.45 to 2.61.
        These results suggest that \method\ Score is more
        robust to variations in the relative performance
        of individual methods
        (see Appendix~\ref{sec:appendix_post_pruning}
        for complete results).
        
        Notably, in these two Qwen3-8B configurations
        (40\% and 60\% pruning), where \method\ Score achieves lower post-pruning accuracy than Magnitude Ratio, as Table~\ref{tab:main_results_qwen3_8b} demonstrates, the layers selected by \method\ Score ultimately achieve the best final accuracy after restoration, with a larger performance margin over the next-best baseline than before restoration. This suggests that the layers chosen by \method\ Score exhibit higher recoverability, as further supported by the cross-ablation study (Appendix~\ref{app:cross_ablation}).

    \subsection{Parameter-Efficient Restoration}
        \label{sec:analysis_restoration}
        Table~\ref{tab:summary_recovery_module_ablation_qwen3_8b} compares recovery modules applied to the same set of layers selected by \method\ Score on Qwen3-8B. Without any recovery module, the pruned model drops substantially; inserting \method\ module recovers a significant portion of this loss, yielding gains of 9.54\,pp at 40\% pruning and 3.10\,pp at 60\%. While \method\ module sacrifices a small amount of accuracy compared to Linear Patch, the parameter reduction is disproportionately large: $17\times$ fewer at 40\% and $7\times$ fewer at 60\%. In other words, a marginal accuracy trade-off translates into an order-of-magnitude saving in trainable parameters, demonstrating that the combination of residual learning, non-linear activation, and score-driven rank allocation enables highly efficient restoration (see Appendix~\ref{app:component_ablation}
for component-wise ablation results).

        Comparing the adaptive and uniform rank variants further confirms the value of score-driven allocation: adaptive ranking consistently improves accuracy with no additional parameters (+0.61\,pp at 40\%, +0.16\,pp at 60\%). This zero-cost gain demonstrates that aligning recovery capacity with each layer group's reconstruction difficulty is inherently more efficient than distributing capacity uniformly.

        \begin{table}[t]
\centering
\scriptsize
\setlength{\tabcolsep}{4pt}
\renewcommand{\arraystretch}{1.08}

\newcommand{\RatioHeader}{\raisebox{-0.45ex}{\makecell[c]{\textbf{Ratio} \\[-1pt] \((\mathbf{L_p}/\mathbf{L_t})\)}}}
\newcommand{\RatioCell}[2]{\makecell[c]{\rule{0pt}{3.2ex}#1 \\[-1pt] (#2)}}

\resizebox{\columnwidth}{!}{%
\begin{tabular}{c|c|c|c}
\Xhline{1.1pt}
\RatioHeader
& \textbf{Recovery Module}
& \textbf{\#Params}
& \textbf{Avg.} \\
\hline

\multirow{4}{*}{\RatioCell{40\%}{14/36}}
& No Module          & 0          & 45.48 \\
& Linear Patch       & $\times$17 (67M) & 55.28 \\
& \cellcolor{orange!12}\textbf{\method\ (uniform rank)}
& \cellcolor{orange!12}$\times$1 (4M)
& \cellcolor{orange!12}54.41 \\
& \cellcolor{orange!12}\textbf{\method\ (adaptive rank)}
& \cellcolor{orange!12}$\times$1 (4M)
& \cellcolor{orange!12}55.02 \\
\hline

\multirow{4}{*}{\RatioCell{60\%}{22/36}}
& No Module          & 0          & 39.33 \\
& Linear Patch       & $\times$7 (34M) & 43.19 \\
& \cellcolor{orange!12}\textbf{\method\ (uniform rank)}
& \cellcolor{orange!12}$\times$1 (5M)
& \cellcolor{orange!12}42.27 \\
& \cellcolor{orange!12}\textbf{\method\ (adaptive rank)}
& \cellcolor{orange!12}$\times$1 (5M)
& \cellcolor{orange!12}42.43 \\
\Xhline{1.1pt}

\end{tabular}
}
\caption{Ablation study of recovery modules on Qwen3-8B using the layers selected by \method~under the same pruning setting. \method~(uniform) applies the same rank to each module. $L_p$ and $L_t$ denote the numbers of pruned and total layers, respectively. Avg. denotes the average accuracy. Detailed task-wise results are provided in Appendix~\ref{sec:appendix_recovery_module_ablation}.}
\label{tab:summary_recovery_module_ablation_qwen3_8b}
\end{table}

\section{Related Work}
\label{sec:related_work}

\paragraph{Layer Pruning for LLMs.}
While unstructured sparsity pruning~\citep{han2015learning,frantar2023sparsegpt,sun2024wanda} and width-wise structured pruning such as LLM-Pruner~\citep{ma2023llmpruner} and SliceGPT~\citep{ashkboos2024slicegpt} effectively reduce parameter counts, realizing actual inference speedups often involves specialized sparse kernels~\citep{frantar2023sparsegpt,van2023llmsurgeon,zhang2024plug}. Layer pruning, by removing entire transformer blocks, offers a complementary approach that directly reduces model depth for immediate wall-clock acceleration. Our work focuses on advancing this highly practical paradigm.

\paragraph{Layer Selection and Metric Aggregation.}
Existing layer pruning methods predominantly rely on single selection metrics. For instance, SLEB~\citep{song2024sleb} uses iterative perplexity degradation, while Shortened LLaMA~\citep{kim2024shortened} relies on Taylor-based importance. LinearPatch~\citep{guo2025linearpatch} and LLM-Streamline~\citep{yao2024llmstreamline} select layers using cosine similarity.
While broader compression literature has explored combining metrics via linear weighting~\citep{mugnaini2024layer}, our method differentiates itself by introducing a copula-veto framework.

\paragraph{Parameter-Efficient Recovery.}
To restore performance after layer removal, recent methods typically introduce full-rank restoration modules to compensate for the transformations lost by excised layers~\citep{guo2025linearpatch,yao2024llmstreamline}.
In the broader context of parameter-efficient fine-tuning, methods like
LoRA~\citep{hu2021lora}, Adapters~\citep{houlsby2019parameter}, and
BitFit~\citep{zaken2021bitfit} reduce adaptation cost by training only a small
set of parameters. For low-rank adaptation, AdaLoRA~\citep{zhang2023adaptive},
DyLoRA~\citep{valipour2022dylora}, RankAdaptor~\citep{zhou2024rankadaptor}, RA-LoRA~\citep{kim2024ralora}, SoRA~\citep{ding2023sora}, IncreLoRA~\citep{zhang2023increlora}, PRILoRA~\citep{benedek2024prilora}, ARD-LoRA~\citep{shinwari2025ardlora}, and E$^2$LoRA~\citep{li2026e2lora}
explore adaptive or dynamic allocation of low-rank budgets across modules or
layers. Extending this concept to layer pruning, we simply repurpose our
selection scores to adaptively allocate rank capacity across the recovery
modules.

\section{Conclusion}

    We propose \method, a layer pruning framework that integrates multiple importance metrics through a copula-based veto score for robust layer selection. For parameter-efficient yet effective recovery, \method\ combines low-rank decomposition, residual learning, and non-linear activations in a lightweight restoration module, while adaptively allocating rank based on the resulting layer scores. Experiments on LLaMA2 and Qwen3 demonstrate state-of-the-art or competitive accuracy across pruning ratios, while requiring approximately 4$\times$ fewer trainable parameters.

\section{Limitations}

Although \method{} achieves effective layer pruning and recovery, it still introduces additional computational overhead. 
First, the recovery stage requires extra training after pruning, which increases the overall compression time. 
Second, computing multiple layer-importance metrics can be time-consuming, especially for iterative metrics that require repeated forward evaluations over candidate layers.
Although \method{} substantially reduces the number
of trainable restoration parameters, this parameter
efficiency does not necessarily translate into lower
end-to-end computational cost.
As a result, the proposed framework is more suitable for offline model compression than for scenarios that require rapid, on-the-fly pruning. 
Reducing the cost of metric computation and recovery training remains an important direction for future work.

\section*{Acknowledgments}

This work was supported by the National Research
Foundation of Korea (NRF) grant funded by the Korea
government (MSIT and MOE: RS-2025-16063688,
MSIT: RS-2025-02215813, RS-2026-25491306).


\bibliography{custom}

\newpage
\appendix
\begin{center}
    {\Large\textbf{Appendices}}
\end{center}

\begin{table*}[t]
\centering
\small
\setlength{\tabcolsep}{4pt}
\renewcommand{\arraystretch}{1.00}

\resizebox{\textwidth}{!}{%
\begin{tabular}{cclp{0.72\textwidth}}
\toprule
\textbf{Model}
& $\mathbf{L_p/L_t}$
& \textbf{Method}
& \textbf{Pruned layer index} \\
\midrule

\multirow{18}{*}{\rotatebox{90}{LLaMA2-7B}}
& \multirow{6}{*}{7/32}
& SLEB
& $[10,11,14,15,23,24,27]$ \\
& & Shortened LLaMA
& $[23,30)$ \\
& & LLM-Streamline
& $[22,29)$ \\
& & Linear Patch
& $[23,30)$ \\
& & Magnitude (Ours)
& $[23,30)$ \\
& & \textbf{\method}
& $[23,30)$ \\
\cmidrule{2-4}

& \multirow{6}{*}{13/32}
& SLEB
& $[17,30)$ \\
& & Shortened LLaMA
& $[17,30)$ \\
& & LLM-Streamline
& $[18,31)$ \\
& & Linear Patch
& $[18,31)$ \\
& & Magnitude (Ours)
& $[18,31)$ \\
& & \textbf{\method}
& $[18,31)$ \\
\cmidrule{2-4}

& \multirow{6}{*}{19/32}
& SLEB
& $[11,30)$ \\
& & Shortened LLaMA
& $[6,25)$ \\
& & LLM-Streamline
& $[11,30)$ \\
& & Linear Patch
& $[11,30)$ \\
& & Magnitude (Ours)
& $[11,12,13,14,15,17,18,19,20,21,22,23,24,25,26,27,28,29,30]$ \\
& & \textbf{\method}
& $[12, 31)$ \\
\midrule

\multirow{18}{*}{\rotatebox{90}{LLaMA2-13B}}
& \multirow{6}{*}{8/40}
& SLEB
& $[12,13,14,26,27,29,31,33]$ \\
& & Shortened LLaMA
& $[30,38)$ \\
& & LLM-Streamline
& $[28,36)$ \\
& & Linear Patch
& $[28,36)$ \\
& & Magnitude (Ours)
& $[27,29,30,31,32,33,34,35]$ \\
& & \textbf{\method}
& $[27,28,29,31,32,33,34,35]$ \\
\cmidrule{2-4}

& \multirow{6}{*}{16/40}
& SLEB
& $[10,11,12,13,14,19,22,25,26,27,29,30,31,32,33,35]$ \\
& & Shortened LLaMA
& $[22,38)$ \\
& & LLM-Streamline
& $[21,37)$ \\
& & Linear Patch
& $[22,38)$ \\
& & Magnitude (Ours)
& $[23,39)$ \\
& & \textbf{\method}
& $[22,38)$ \\
\cmidrule{2-4}

& \multirow{6}{*}{24/40}
& SLEB
& $[7,8,9,10,11,12,13,14,15,18,19,22,23,24,25,26,27,29,30,31,32,33,35,37]$ \\
& & Shortened LLaMA
& $[13,15,16,17,18,19,20,21,22,23,24,25,26,27,28,29,30,31,32,33,34,35,36,37]$ \\
& & LLM-Streamline
& $[10,34)$ \\
& & Linear Patch
& $[15,39)$ \\
& & Magnitude (Ours)
& $[15,39)$ \\
& & \textbf{\method}
& $[13,15,17,18,19,20,21,22,23,24,25,26,27,28,29,30,31,32,33,34,35,36,37,38]$ \\
\midrule

\multirow{18}{*}{\rotatebox{90}{Qwen3-8B}}
& \multirow{6}{*}{7/36}
& SLEB
& $[1,8)$ \\
& & Shortened LLaMA
& $[4,25,26,27,29,30,31]$ \\
& & LLM-Streamline
& $[27,34)$ \\
& & Linear Patch
& $[26,33)$ \\
& & Magnitude (Ours)
& $[20,21,26,27,28,31,32]$ \\
& & \textbf{\method}
& $[2, 20, 25, 26, 27, 31, 32]$ \\
\cmidrule{2-4}

& \multirow{6}{*}{14/36}
& SLEB
& $[1,15)$ \\
& & Shortened LLaMA
& $[4,20,21,23,33]$ \\
& & LLM-Streamline
& $[14,28)$ \\
& & Linear Patch
& $[13,27)$ \\
& & Magnitude (Ours)
& $[2, 15, 17, 18, 20, 21, 25, 26, 27, 28, 29, 31, 32, 33]$ \\
& & \textbf{\method}
& $[2, 17, 18, 20, 21, 25, 26, 27, 28, 29, 30, 31, 32, 33]$ \\
\cmidrule{2-4}

& \multirow{6}{*}{22/36}
& SLEB
& $[1,23)$ \\
& & Shortened LLaMA
& $[4,5,7,13,16,17,18,19,20,21,22,23,24,25,26,27,28,29,30,31,32,33]$ \\
& & LLM-Streamline
& $[8,30)$ \\
& & Linear Patch
& $[11,33)$ \\
& & Magnitude (Ours)
& $[2,7,11,12,13,14,15,16,17,18,19,20,21,25,26,27,28,29,30,31,32,33]$ \\
& & \textbf{\method}
& $[2, 14, 15, 16, 17, 18, 19, 20, 21, 22, 23, 24, 25, 26, 27, 28, 29, 30, 31, 32, 33, 34]$ \\
\bottomrule
\end{tabular}%
}

\caption{
Details of pruning settings. The table reports
pruned layer indices for each model, pruning ratio,
and method. $L_p$ and $L_t$ denote the numbers of
pruned and total layers, respectively.
}
\label{tab:pruning_settings}
\end{table*}

\begin{figure*}[t]
\centering
\includegraphics[width=0.95\textwidth]{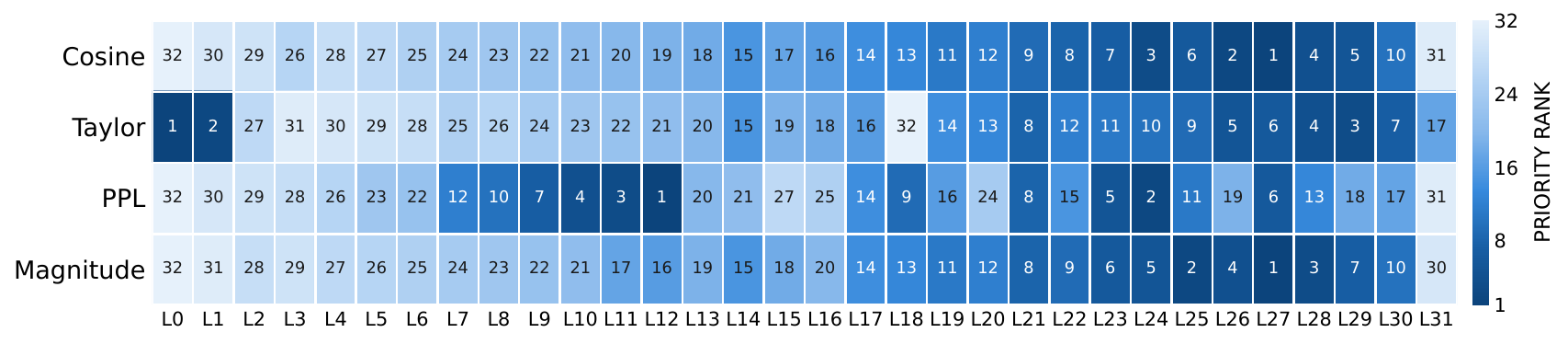}
\caption{
Layer removal priority heatmap for LLaMA2-7B.
Each row corresponds to a pruning metric, and each column corresponds to a transformer layer from L0 to L31.
The cell values and colors indicate the priority rank, where rank 1 denotes the layer selected for earliest removal and rank 32 denotes the layer selected for latest removal.
}
\label{fig:metric_rank_heatmap}
\end{figure*}

\section{Details of Pruning}
\label{sec:appendix_metrics_details}

\subsection{Details of Pruning Settings}
\label{sec:appendix_pruning_settings}

Table~\ref{tab:pruning_settings} reports the pruned layer indices for each method.

\subsection{Detailed Formulation of Importance Metrics}
\label{sec:appendix_metrics}

This section provides the formal definitions and intuitions for the four importance metrics used in our layer selection framework. 
Let $\mathcal{M}$ denote the base language model, and let $\mathbf{h}_l, \mathbf{h}_{l+1} \in \mathbb{R}^D$ denote the input and output hidden states of the $l$-th transformer block, where $D$ is the hidden dimension.

\paragraph{Cosine Similarity.}
Cosine Similarity is based on the intuition that a transformer block close to an identity mapping contributes only marginally to the representation. 
We compute the expected cosine similarity over a calibration dataset $\mathcal{D}$:
\[
S_{\text{cos}}(l) =
\mathbb{E}_{x \sim \mathcal{D}}
\left[
\frac{\mathbf{h}_l \cdot \mathbf{h}_{l+1}}
{\|\mathbf{h}_l\|_2 \|\mathbf{h}_{l+1}\|_2}
\right].
\]
A layer with $S_{\text{cos}}(l)$ close to $1$ is regarded as highly redundant and is assigned a higher pruning priority.

\paragraph{Taylor-based Block Importance.}
Taylor-based block importance estimates the contribution of each transformer block to the calibration loss using a first-order Taylor approximation. 
Directly measuring the loss change after removing each block is computationally expensive; therefore, we approximate loss sensitivity using the product between each weight parameter and its gradient.

Let $k$ index the linear projections inside the $l$-th transformer block, such as the query, key, value, and output projections in attention, or the up, gate, and down projections in the FFN. 
Let $W_{i,j}^{k,l}$ denote the $(i,j)$-th element of the weight matrix $W^{k,l}$ in the $k$-th linear projection of the $l$-th block. 
For a calibration dataset $\mathcal{D}$, the first-order contribution of this weight to the calibration loss is approximated as
\[
\left|
\frac{\partial \mathcal{L}(\mathcal{D})}{\partial W_{i,j}^{k,l}}
W_{i,j}^{k,l}
\right|.
\]

The block-level Taylor importance score is obtained by summing this quantity over all linear projections and weight elements in the block:
\[
S_{\mathrm{taylor}}(l)
=
\sum_{k}\sum_{i}\sum_{j}
\left|
\frac{\partial \mathcal{L}(\mathcal{D})}{\partial W_{i,j}^{k,l}}
W_{i,j}^{k,l}
\right|.
\]
A smaller $S_{\mathrm{taylor}}(l)$ indicates that removing the block is expected to have a smaller first-order effect on the calibration loss, and thus the block is assigned a higher pruning priority.

\paragraph{Iterative Perplexity.}
Iterative Perplexity directly evaluates the calibration language modeling loss of the model after removing each candidate transformer block. 
A lower perplexity indicates that the model better preserves its next-token prediction capability after removing the candidate block.

Let $\mathcal{P}_{k-1}=\{l_1,\dots,l_{k-1}\}$ denote the set of blocks pruned before the $k$-th pruning step. 
For a candidate block $l \notin \mathcal{P}_{k-1}$, we compute the calibration loss of the model after removing both the previously pruned blocks and the candidate block:
\[
S_{\mathrm{ppl}}(l)
=
-\frac{1}{K}
\sum_{t=1}^{K}
\log 
p_{\mathcal{M}\setminus(\mathcal{P}_{k-1}\cup\{l\})}
(w_t \mid w_{<t}).
\]
Here, $w_1,\dots,w_K$ denotes the tokenized calibration sequence, and 
$\mathcal{M}\setminus(\mathcal{P}_{k-1}\cup\{l\})$ denotes the model with both the previously pruned blocks and the candidate block removed. 
Because this score is recomputed at each pruning step using the currently pruned model, it reflects the relative importance of each candidate block conditioned on the blocks already removed. 
A smaller $S_{\mathrm{ppl}}(l)$ therefore indicates a higher pruning priority.

\paragraph{Magnitude Ratio.}
Magnitude Ratio measures the relative size of the residual update added by each transformer block compared to its input hidden state. 
LinearPatch shows that layer pruning can introduce activation magnitude mismatch, which may propagate through subsequent layers and degrade performance. 
Motivated by this observation, we quantify how much each block changes the input representation using a normalized magnitude ratio.

Let $\mathbf{h}_l$ and $\mathbf{h}_{l+1}$ denote the input and output hidden states of the $l$-th transformer block. 
Since transformer blocks follow a residual structure, $\mathbf{h}_{l+1}-\mathbf{h}_l$ corresponds to the residual update added by the block. 
We define Magnitude Ratio over the calibration dataset $\mathcal{D}$ as
\[
S_{\mathrm{mag}}(l)
=
\mathbb{E}_{x \sim \mathcal{D}}
\left[
\frac{
\|\mathbf{h}_{l+1}(x)-\mathbf{h}_{l}(x)\|_2
}{
\|\mathbf{h}_{l}(x)\|_2
}
\right].
\]
In practice, we compute this ratio for each sample and token, and then average it over all tokens. 
A smaller $S_{\mathrm{mag}}(l)$ indicates that the block adds only a small residual update relative to the input hidden state. 
Such a block is considered to induce limited representational change and is therefore assigned a higher pruning priority.

\subsection{Layer Rankings by Individual Metrics}
\label{sec:appendix_layer_rankings}

Figure~\ref{fig:metric_rank_heatmap} visualizes the layer removal priorities produced by the four pruning metrics on LLaMA2-7B. 
Darker colors indicate lower ranks, corresponding to higher pruning priority. 
The figure shows that different metrics induce distinct layer-ranking patterns.

\section{Additional Method Details}
\label{sec:appendix_method}

\subsection{Metric Reliability Estimation}
\label{sec:appendix_copa_weight}

We estimate the reliability weight \(w_m\) of each pruning metric from individual pruning performance.
For each metric, we perform layer selection using only that metric while disabling all other metrics.
The metric set consists of cosine similarity, magnitude, Taylor, and iterative PPL.

We remove the selected layers under a calibration pruning ratio of \(0.6\), assuming that metrics preserving performance under aggressive pruning provide more reliable removal signals.
The resulting pruned model is evaluated on COPA in a zero-shot setting, selected for its small evaluation set and low computational cost, enabling efficient estimation of metric-wise pruning quality (see Appendix~\ref{app:sensitivity}
for proxy-task sensitivity analysis).
This yields
\begin{equation}
    \mathrm{acc}_m
    =
    \mathrm{Acc}_{\mathrm{COPA}}
    \left(
    f_{\mathrm{pruned}}^{(m)}
    \right),
    \label{eq:appendix_metric_acc}
\end{equation}
where \(f_{\mathrm{pruned}}^{(m)}\) denotes the model pruned according to metric \(m\).

We convert the metric-wise accuracies into normalized reliability weights using a temperature-scaled softmax:
\begin{equation}
    w_m
    =
    \frac{
    \exp(\mathrm{acc}_m / T)
    }{
    \sum_{k=1}^{M} \exp(\mathrm{acc}_k / T)
    },
    \qquad
    \sum_{m=1}^{M} w_m = 1 .
    \label{eq:appendix_metric_weight}
\end{equation}
We set \(T=3\) for LLaMA2-7B and \(T=4\) for LLaMA2-13B and Qwen3-8B (see Appendix~\ref{app:sensitivity} for temperature sensitivity analysis).
The metric with the largest weight is selected as the primary pruning metric:
\begin{equation}
    m^* = \arg\max_m w_m .
    \label{eq:appendix_best_metric}
\end{equation}
The remaining metrics are then aggregated with the Clayton copula, as described in the main text.

\subsection{Estimating Copula-based Veto Strength}
\label{sec:appendix_copula}

This section describes how we interpret and estimate the veto strength in Copula-Veto using the Clayton copula. 
The Clayton copula explicitly models lower-tail dependence, making it suitable for capturing cases where multiple pruning metrics simultaneously assign low percentile scores to the same layer. In \method, after selecting the primary metric \(m^*\), the Clayton copula is applied to the remaining metrics \(m \neq m^*\).

For two pruning metrics with percentile scores $U_1$ and $U_2$, the lower-tail dependence coefficient is defined as ~\citep{kato2022copula}:
\[
    \lambda_L
    =
    \lim_{u \to 0^+}
    \Pr(U_2 \leq u \mid U_1 \leq u)
    =
    2^{-1/\theta}.
\]
Here, $\theta$ is the copula parameter controlling the strength of lower-tail dependence. 
A smaller $\theta$ indicates weaker lower-tail dependence, and as $\theta \to 0$, the copula approaches independence. 
Conversely, a larger $\theta$ assigns greater importance to events in which low percentile scores occur simultaneously, making the aggregation behavior closer to a hard veto.

We do not treat $\theta$ as a fixed hyperparameter. 
Instead, we estimate it from the ranking dependence among the remaining pruning metrics.
Specifically, after excluding the primary metric \(m^*\), we compute Kendall's \(\tau\) for every pair of remaining metrics and define their average as \(\bar{\tau}\).
We then estimate $\theta$ using the method-of-moments relationship for the Clayton copula~\citep{li2020multiple}:
\[
    \hat{\theta}
    =
    \frac{2\bar{\tau}}{1-\bar{\tau}} .
\]
This estimation procedure adaptively controls the veto strength according to the dependency structure among metrics. 
When the remaining metrics are weakly correlated, a small \(\hat{\theta}\) is obtained, producing a score closer to consensus-based aggregation.
When multiple remaining metrics exhibit similar ranking structures, a larger \(\hat{\theta}\) is obtained, strengthening the lower-tail veto effect. Thus, \method{} computes layer importance scores in a data-adaptive manner based on the metric ranking structure, without relying on a manually specified veto threshold.

\subsection{Initialization of the Low-Rank Restoration Module}
\label{sec:appendix_module}

This section describes the initialization strategy for the low-rank restoration module. 
Since the proposed module is inserted in a residual form, it is desirable for the module to initially behave as an identity mapping and avoid perturbing hidden states. 
At the same time, the learnable low-rank subspace should be aligned with directions that are likely to require correction after pruning. Inspired by LinearPatch~\citep{guo2025linearpatch}, which corrects activation magnitude mismatch using Hadamard transformation and channel-wise scaling, we initialize the low-rank subspace toward Hadamard directions where large channel-wise mismatch is observed.

To this end, we estimate a channel-wise scaling vector $\mathbf{d}_j$ for the $j$-th removed layer group using the calibration set. 
The deviation from identity scaling is defined as:
\[
    \boldsymbol{\delta}_j
    =
    \mathbf{d}_j - \mathbf{1}.
\]
We then select the top-$r_j$ Hadamard directions with the largest values of $|\boldsymbol{\delta}_j|$:
\[
    \mathcal{I}_j
    =
    \operatorname{TopK}
    \left(
    |\boldsymbol{\delta}_j|,
    r_j
    \right).
\]
Let $H$ denote the Hadamard matrix. 
The first projection matrix $A_j$ is initialized as
\[
    A_j^{(0)}
    =
    H[:,\mathcal{I}_j]
    \operatorname{diag}
    \left(
    \sqrt{
    |\boldsymbol{\delta}_j[\mathcal{I}_j]|
    }
    \right).
\]
This initialization aligns $A_j$ with Hadamard subspaces in which large magnitude mismatch is observed, allowing the module to allocate greater representational capacity to directions that are more likely to require correction.

The second projection matrix $B_j$ is initialized as a zero matrix:
\[
    B_j^{(0)}
    =
    \mathbf{0}.
\]
As a result, the initial residual branch satisfies
\[
    \phi(X_j A_j^{(0)})B_j^{(0)}
    =
    \mathbf{0},
\]
and the entire restoration module behaves as an identity mapping immediately after insertion. 
This prevents abrupt perturbations to hidden states after pruning. 
During training, the residual branch gradually learns only the correction needed for the removed layer group, enabling stable and parameter-efficient restoration.

\begin{table}[t]
\centering
\fontsize{6.5pt}{7.2pt}\selectfont
\setlength{\tabcolsep}{3pt}
\renewcommand{\arraystretch}{1.35}

\resizebox{\columnwidth}{!}{%
\begin{tabular}{c|c|cc|>{\columncolor{gray!12}}c}
\Xhline{1.1pt}
\textbf{Model}
& \makecell[c]{\textbf{Ratio}\\[-1pt]$(L_p/L_t)$}
& \textbf{Magnitude}
& \textbf{\method}
& \textbf{$\Delta$ (pp)} \\
\hline

\multirow{3}{*}{LLaMA2-7B}
& \makecell{20\%\\(7/32)}
& 56.67 $\pm$ 0.00
& \textbf{56.87} $\pm$ 0.46
& \textbf{+0.20} \\

& \makecell{40\%\\(13/32)}
& \textbf{49.00} $\pm$ 0.00
& 48.67 $\pm$ 0.73
& $-$0.33 \\

& \makecell{60\%\\(19/32)}
& 40.40 $\pm$ 0.00
& \textbf{41.31} $\pm$ 0.22
& \textbf{+0.91} \\
\hline

\multirow{3}{*}{LLaMA2-13B}
& \makecell{20\%\\(8/40)}
& \textbf{65.32} $\pm$ 0.00
& 65.21 $\pm$ 0.06
& $-$0.11 \\

& \makecell{40\%\\(16/40)}
& 51.76 $\pm$ 0.00
& \textbf{54.40} $\pm$ 1.33
& \textbf{+2.64} \\

& \makecell{60\%\\(24/40)}
& 43.51 $\pm$ 0.00
& \textbf{44.56} $\pm$ 0.87
& \textbf{+1.05} \\
\hline

\multirow{3}{*}{Qwen3-8B}
& \makecell{20\%\\(7/36)}
& 59.13 $\pm$ 0.34
& \textbf{59.74} $\pm$ 0.78
& \textbf{+0.61} \\

& \makecell{40\%\\(14/36)}
& 45.30 $\pm$ 1.68
& \textbf{45.48} $\pm$ 0.00
& \textbf{+0.18} \\

& \makecell{60\%\\(22/36)}
& \textbf{39.70} $\pm$ 0.20
& 39.27 $\pm$ 0.14
& $-$0.43 \\

\Xhline{1.1pt}
\end{tabular}%
}

\caption{
Random-seed sensitivity analysis of post-pruning
accuracy on LLaMA2-7B, LLaMA2-13B, and Qwen3-8B.
Each value is the average accuracy over eight
benchmarks (PIQA, WinoGrande, HellaSwag, RACE,
WSC, OpenBookQA, MMLU, and CoPA), reported as
mean $\pm$ standard deviation across five seeds (0--4).
$L_p$ and $L_t$ denote the numbers of pruned
and total layers, respectively.
$\Delta$ denotes the difference in mean average
accuracy of \method~over Magnitude Ratio
in percentage points.
}
\label{tab:seed_robustness}
\end{table}

\begin{table*}[t]
\centering
\scriptsize
\setlength{\tabcolsep}{4pt}
\renewcommand{\arraystretch}{1.15}
\newcommand{\AccHeader}[1]{\makecell[c]{\rule{0pt}{3.2ex}\textbf{#1}}}
\newcommand{\RatioHeader}{\raisebox{-0.45ex}{\makecell[c]{\textbf{Ratio} \\[-1pt] \((\mathbf{L_p}/\mathbf{L_t})\)}}}
\newcommand{\RatioCell}[2]{\makecell[c]{\rule{0pt}{3.4ex}#1 \\[-1pt] (#2)}}
\resizebox{\textwidth}{!}{%
\begin{tabular}{c|c|c|cccccccc>{\columncolor{gray!12}}c}
\Xhline{1.1pt}
\textbf{Model}
& \RatioHeader
& \textbf{Method}
& \AccHeader{PIQA}
& \AccHeader{WG}
& \AccHeader{HeSw}
& \AccHeader{RACE}
& \AccHeader{WSC}
& \AccHeader{OBQA}
& \AccHeader{MMLU}
& \AccHeader{CoPA}
& \AccHeader{Avg.} \\
\hline
\multirow{19}{*}{\rotatebox{90}{LLaMA2-7B}}
& 0\%
& Dense & 79.05 & 69.06 & 75.97 & 39.62 & 80.22 & 44.20 & 41.90 & 87.00 & 64.63 \\
\hhline{~|-----------}
& \multirow{6}{*}{\RatioCell{20\%}{7/32}}
& SLEB & \textbf{73.07} & 59.04 & 62.52 & 32.06 & 69.60 & 36.80 & \underline{24.89} & \textbf{84.00} & 55.25 \\
&
& Shortened LLaMA & \underline{70.40} & \textbf{66.30} & \underline{62.64} & \textbf{33.78} & \textbf{77.66} & \underline{37.20} & 24.36 & \underline{81.00} & \textbf{56.67} \\
&
& LLM-Streamline & 69.97 & \underline{65.67} & \textbf{63.54} & \underline{32.54} & \underline{72.89} & \textbf{37.80} & \textbf{31.04} & 78.00 & \underline{56.43} \\
&
& Linear Patch & \underline{70.40} & \textbf{66.30} & \underline{62.64} & \textbf{33.78} & \textbf{77.66} & \underline{37.20} & 24.36 & \underline{81.00} & \textbf{56.67} \\
&
& Magnitude (Ours) & \underline{70.40} & \textbf{66.30} & \underline{62.64} & \textbf{33.78} & \textbf{77.66} & \underline{37.20} & 24.36 & \underline{81.00} & \textbf{56.67} \\
&
& \cellcolor{orange!12}\textbf{\method}
& \cellcolor{orange!12}\underline{70.40}
& \cellcolor{orange!12}\textbf{66.30}
& \cellcolor{orange!12}\underline{62.64}
& \cellcolor{orange!12}\textbf{33.78}
& \cellcolor{orange!12}\textbf{77.66}
& \cellcolor{orange!12}\underline{37.20}
& \cellcolor{orange!12}24.36
& \cellcolor{orange!12}\underline{81.00}
& \textbf{56.67} \\
\hhline{~|-----------}
& \multirow{6}{*}{\RatioCell{40\%}{13/32}}
& SLEB & \textbf{62.89} & 52.25 & \textbf{42.70} & \underline{29.09} & 57.88 & \underline{30.00} & 25.07 & 68.00 & 45.99 \\
&
& Shortened LLaMA & \underline{57.56} & \textbf{59.51} & \underline{41.38} & 27.94 & \underline{58.61} & 26.40 & \textbf{33.24} & \underline{70.00} & \underline{46.83} \\
&
& LLM-Streamline & \underline{57.56} & \textbf{59.51} & \underline{41.38} & 27.94 & \underline{58.61} & 26.40 & \textbf{33.24} & \underline{70.00} & \underline{46.83} \\
&
& Linear Patch & \underline{57.56} & \underline{58.56} & 41.27 & \textbf{29.57} & \textbf{69.23} & \textbf{31.00} & \underline{32.77} & \textbf{72.00} & \textbf{49.00} \\
&
& Magnitude (Ours) & \underline{57.56} & \underline{58.56} & 41.27 & \textbf{29.57} & \textbf{69.23} & \textbf{31.00} & \underline{32.77} & \textbf{72.00} & \textbf{49.00} \\
&
& \cellcolor{orange!12}\textbf{\method}
& \cellcolor{orange!12}\underline{57.56}
& \cellcolor{orange!12}\underline{58.56}
& \cellcolor{orange!12}41.27
& \cellcolor{orange!12}\textbf{29.57}
& \cellcolor{orange!12}\textbf{69.23}
& \cellcolor{orange!12}\textbf{31.00}
& \cellcolor{orange!12}\underline{32.77}
& \cellcolor{orange!12}\textbf{72.00}
& \textbf{49.00} \\
\hhline{~|-----------}
& \multirow{6}{*}{\RatioCell{60\%}{19/32}}
& SLEB & 51.63 & 49.57 & 26.77 & \textbf{25.17} & 49.82 & 25.40 & 24.24 & 55.00 & 38.45 \\
&
& Shortened LLaMA & \textbf{53.26} & 49.88 & \textbf{30.27} & \underline{25.07} & 49.82 & \underline{27.60} & \underline{25.25} & \underline{65.00} & \underline{40.77} \\
&
& LLM-Streamline & 51.63 & 49.57 & 26.77 & \textbf{25.17} & 49.82 & 25.40 & 24.24 & 55.00 & 38.45 \\
&
& Linear Patch & 51.63 & 49.57 & 26.77 & \textbf{25.17} & 49.82 & 25.40 & 24.24 & 55.00 & 38.45 \\
&
& Magnitude (Ours) & 50.38 & \textbf{52.25} & 28.41 & 24.98 & \textbf{52.01} & \textbf{29.40} & 24.24 & \underline{65.00} & 40.40 \\
&
& \cellcolor{orange!12}\textbf{\method}
& \cellcolor{orange!12}\underline{52.88}
& \cellcolor{orange!12}\underline{49.96}
& \cellcolor{orange!12}\underline{29.14}
& \cellcolor{orange!12}\textbf{25.17}
& \cellcolor{orange!12}\underline{51.65}
& \cellcolor{orange!12}26.80
& \cellcolor{orange!12}\textbf{26.71}
& \cellcolor{orange!12}\textbf{69.00}
& \textbf{41.41} \\
\hline
\multirow{19}{*}{\rotatebox{90}{LLaMA2-13B}}
& 0\%
& Dense & 80.52 & 72.30 & 79.38 & 40.48 & 86.81 & 45.40 & 52.09 & 91.00 & 68.50 \\
\hhline{~|-----------}
& \multirow{6}{*}{\RatioCell{20\%}{8/40}}
& SLEB & \textbf{76.66} & 65.11 & 70.54 & 36.17 & 76.92 & 39.40 & 30.30 & 84.00 & 59.89 \\
&
& Shortened LLaMA & 74.65 & \underline{70.24} & 65.33 & 34.45 & 79.49 & \textbf{43.20} & 47.96 & 83.00 & 62.29 \\
&
& LLM-Streamline & \underline{75.30} & 69.53 & \underline{72.40} & \underline{38.28} & 79.85 & 41.00 & \textbf{52.31} & 89.00 & 64.71 \\
&
& Linear Patch & \underline{75.30} & 69.53 & \underline{72.40} & \underline{38.28} & 79.85 & 41.00 & \textbf{52.31} & 89.00 & 64.71 \\
&
& Magnitude (Ours) & 75.19 & \textbf{71.27} & 72.07 & \underline{38.28} & \textbf{82.42} & \underline{41.80} & 51.54 & \underline{90.00} & \textbf{65.32} \\
&
& \cellcolor{orange!12}\textbf{\method}
& \cellcolor{orange!12}74.76
& \cellcolor{orange!12}\underline{70.24}
& \cellcolor{orange!12}\textbf{72.98}
& \cellcolor{orange!12}\textbf{38.95}
& \cellcolor{orange!12}\underline{81.68}
& \cellcolor{orange!12}40.40
& \cellcolor{orange!12}\underline{51.94}
& \cellcolor{orange!12}\textbf{91.00}
& \underline{65.24} \\
\hhline{~|-----------}
& \multirow{6}{*}{\RatioCell{40\%}{16/40}}
& SLEB & \textbf{71.06} & 59.75 & \textbf{55.57} & \underline{32.54} & \underline{67.40} & \underline{34.00} & 25.23 & \textbf{80.00} & {53.19} \\
&
& Shortened LLaMA & 65.02 & \textbf{66.61} & 51.62 & 30.43 & \textbf{73.26} & 33.40 & \underline{44.23} & \underline{78.00} & \textbf{55.32}\\
&
& LLM-Streamline & \underline{65.18} & 62.12 & \underline{55.30} & \textbf{34.45} & 66.30 & 31.80 & \textbf{46.90} & 75.00 & \underline{54.63} \\
&
& Linear Patch & 65.02 & \textbf{66.61} & 51.62 & 30.43 & \textbf{73.26} & 33.40 & \underline{44.23} & \underline{78.00} & \textbf{55.32} \\
&
& Magnitude (Ours) & 61.92 & \underline{62.67} & 47.14 & 27.85 & 66.30 & \textbf{35.60} & 36.63 & 76.00 & 51.76 \\
&
& \cellcolor{orange!12}\textbf{\method}
& \cellcolor{orange!12}65.02
& \cellcolor{orange!12}\textbf{66.61}
& \cellcolor{orange!12}51.62
& \cellcolor{orange!12}30.43
& \cellcolor{orange!12}\textbf{73.26}
& \cellcolor{orange!12}33.40
& \cellcolor{orange!12}\underline{44.23}
& \cellcolor{orange!12}\underline{78.00}
& \textbf{55.32} \\
\hhline{~|-----------}
& \multirow{6}{*}{\RatioCell{60\%}{24/40}}
& SLEB & \textbf{55.22} & 51.46 & 32.04 & 25.17 & \underline{56.04} & \textbf{28.20} & \underline{25.40} & 66.00 & 42.44 \\
&
& Shortened LLaMA & 54.62 & 55.01 & 32.88 & 25.45 & \textbf{56.78} & \underline{28.00} & 24.63 & \underline{68.00} & 43.17 \\
&
& LLM-Streamline & 50.65 & 52.09 & 29.39 & 24.69 & 50.55 & 26.00 & 24.67 & 66.00 & 40.51 \\
&
& Linear Patch & \underline{55.01} & \underline{56.91} & \underline{33.08} & \textbf{27.46} & 54.58 & 27.40 & 23.66 & \textbf{70.00} & \underline{43.51} \\
&
& Magnitude (Ours) & \underline{55.01} & \underline{56.91} & \underline{33.08} & \textbf{27.46} & 54.58 & 27.40 & 23.66 & \textbf{70.00} & \underline{43.51} \\
&
& \cellcolor{orange!12}\textbf{\method}
& \cellcolor{orange!12}54.46
& \cellcolor{orange!12}\textbf{57.77}
& \cellcolor{orange!12}\textbf{34.07}
& \cellcolor{orange!12}\underline{26.70}
& \cellcolor{orange!12}55.68
& \cellcolor{orange!12}27.20
& \cellcolor{orange!12}\textbf{25.83}
& \cellcolor{orange!12}\textbf{70.00}
& \textbf{43.96} \\
\hline
\multirow{19}{*}{\rotatebox{90}{Qwen3-8B}}
& 0\%
& Dense & 77.69 & 67.72 & 74.92 & 41.15 & 83.15 & 41.40 & 72.96 & 85.00 & 68.00 \\
\hhline{~|-----------}
& \multirow{6}{*}{\RatioCell{20\%}{7/36}}
& SLEB & 51.14 & 49.64 & 26.36 & 21.05 & 48.72 & 27.80 & 24.36 & 59.00 & 38.51 \\
&
& Shortened LLaMA & 63.82 & 57.77 & \underline{55.81} & 35.60 & 64.84 & 29.40 & 66.93 & \underline{73.00} & 55.90 \\
&
& LLM-Streamline & 66.21 & \underline{60.06} & 55.20 & 31.87 & 66.30 & 33.40 & 46.19 & 60.00 & 52.41 \\
&
& Linear Patch & 61.92 & 59.98 & 51.04 & 31.96 & 68.13 & 30.80 & \textbf{71.82} & 69.00 & 55.58\\
&
& Magnitude (Ours) & \textbf{68.66} & 59.43 & 55.34 & \underline{37.03} & \underline{70.70} & \textbf{34.40} & 69.57 & \underline{73.00} & \underline{58.52} \\
&
& \cellcolor{orange!12}\textbf{\method}
& \cellcolor{orange!12}\underline{68.39}
& \cellcolor{orange!12}\textbf{61.40}
& \cellcolor{orange!12}\textbf{61.21}
& \cellcolor{orange!12}\textbf{37.42}
& \cellcolor{orange!12}\textbf{73.99}
& \cellcolor{orange!12}\underline{33.60}
& \cellcolor{orange!12}\underline{70.06}
& \cellcolor{orange!12}\textbf{74.00}
& \textbf{60.01} \\
\hhline{~|-----------}
& \multirow{6}{*}{\RatioCell{40\%}{14/36}}
& SLEB & 50.71 & 49.01 & 26.49 & 21.91 & 52.01 & 28.40 & 24.05 & 57.00 & 38.70 \\
&
& Shortened LLaMA & 59.36 & \textbf{55.09} & \underline{46.40} & 23.83 & \textbf{56.41} & 28.00 & 23.49 & 59.00 & 43.95 \\
&
& LLM-Streamline & 56.91 & 50.43 & 34.93 & 24.21 & \underline{54.95} & \underline{30.60} & 23.55 & \underline{60.00} & 41.95 \\
&
& Linear Patch & 60.39 & 48.46 & 36.09 & \underline{26.12} & 54.58 & 29.40 & 24.26 & 57.00 & 42.04 \\
&
& Magnitude (Ours) & \textbf{62.62} & \underline{54.30} & 43.98 & \underline{26.12} & \underline{54.95} & 28.40 & \textbf{34.83} & \textbf{67.00} & \textbf{46.53} \\
&
& \cellcolor{orange!12}\textbf{\method}
& \cellcolor{orange!12}\underline{62.51}
& \cellcolor{orange!12}53.28
& \cellcolor{orange!12}\textbf{47.27}
& \cellcolor{orange!12}\textbf{27.46}
& \cellcolor{orange!12}52.75
& \cellcolor{orange!12}\textbf{31.20}
& \cellcolor{orange!12}\underline{34.38}
& \cellcolor{orange!12}55.00
& \underline{45.48} \\
\hhline{~|-----------}
& \multirow{6}{*}{\RatioCell{60\%}{22/36}}
& SLEB & 51.58 & 50.20 & 25.85 & 21.91 & 49.82 & 27.80 & \textbf{25.84} & 54.00 & 38.38 \\
&
& Shortened LLaMA & 50.27 & 50.28 & 24.21 & 21.82 & \textbf{53.11} & 25.80 & 24.58 & 52.00 & 37.76 \\
&
& LLM-Streamline & 50.11 & \underline{50.67} & 26.96 & 20.48 & \underline{51.65} & 27.60 & 24.03 & 56.00 & 38.44 \\
&
& Linear Patch & 49.95 & \textbf{51.62} & \underline{27.78} & \underline{22.20} & 48.35 & 26.20 & 24.32 & 52.00 & 38.68 \\
&
& Magnitude (Ours) & \underline{52.45} & 50.28 & \textbf{28.65} & 21.82 & 50.92 & \textbf{29.60} & 24.60 & \textbf{60.00} & \textbf{39.79} \\
&
& \cellcolor{orange!12}\textbf{\method}
& \cellcolor{orange!12}\textbf{52.72}
& \cellcolor{orange!12}50.04
& \cellcolor{orange!12}27.66
& \cellcolor{orange!12}\textbf{22.30}
& \cellcolor{orange!12}49.82
& \cellcolor{orange!12}\underline{28.00}
& \cellcolor{orange!12}\underline{25.10}
& \cellcolor{orange!12}\underline{59.00}
& \underline{39.33} \\
\Xhline{1.1pt}
\end{tabular}%
}
\caption{Post-pruning performance. $L_p$ and $L_t$ denote the numbers of pruned and total layers, respectively.}
\label{tab:main_results_post-pruning}
\end{table*}

\subsection{Baseline Layer Selection Data}
\label{sec:appendix_baseline_selection_data}

For baseline layer selection, we follow the calibration data settings used in the original baseline papers. 
Specifically, Shortened LLaMA uses 10 samples from BookCorpus with a sequence length of 128 and seed 1234. 
SLEB uses 128 samples from WikiText-2 with a sequence length of 2,048 and seed 0. 
LinearPatch uses 128 samples from WikiText-2 with a sequence length of 2,048 and seed 2.

For LLM-Streamline, we follow the original calibration setup except for the dataset, which we replace with WikiText-2. 
Accordingly, LLM-Streamline uses 500 samples from WikiText-2 with a sequence length of 2,048 and seed 2.

\section{Detailed Experimental Results}
\label{sec:appendix_results_details}

\subsection{Metric Aggregation Analysis}
\label{sec:appendix_metric_aggregation}

Detailed task-wise results for individual and aggregated layer-selection metrics are provided in Table~\ref{tab:metric_taskwise_qwen3_8b}. 
The table compares individual metrics, including cosine similarity, Taylor importance, perplexity, and magnitude, with aggregated metrics: Majority (Eq.~\ref{eq:majority}), Veto (Eq.~\ref{eq:veto}), and Heuristic (Eq.~\ref{eq:ens}). 
All results are reported on Qwen3-8B under 20\%, 40\% and 60\% pruning ratios. 

\subsection{Random-Seed Sensitivity Analysis}
\label{app:seed_robustness}

We evaluate the robustness of layer selection across
five random seeds (0--4) on LLaMA2-7B, LLaMA2-13B,
and Qwen3-8B at 20\%, 40\%, and 60\% pruning ratios.
Table~\ref{tab:seed_robustness} reports the mean and
standard deviation of accuracy across the five seeds.
Overall, the results exhibit trends similar to those
observed with the default seed (0), with \method\
Score maintaining superior or competitive performance
across the evaluated configurations.

\subsection{Post-Pruning Performance}
\label{sec:appendix_post_pruning}
Detailed task-wise results for post-pruning performance are provided in Table~\ref{tab:main_results_post-pruning}. 
The table reports post-pruning performance on LLaMA2-7B, LLaMA2-13B, and Qwen3-8B under 20\%, 40\% and 60\% pruning ratios. 
We report the average accuracy across 8 downstream tasks: PIQA, WinoGrande, HellaSwag, RACE, WSC273, OpenBookQA, MMLU, and CoPA.

To further assess robustness, we measure the
accuracy gap between each layer selection method
and the best-performing method on each benchmark.
Table~\ref{tab:robustness_gap_full} reports the
mean and standard deviation of these gaps across
the eight benchmarks under 20\%, 40\%, and 60\%
pruning ratios.
The results show that \method\ Score achieves
the lowest or second-lowest mean gap across all
evaluated configurations, indicating relatively
stable performance even when it does not achieve
the highest accuracy.

\subsection{Recovery Module Ablation}
\label{sec:appendix_recovery_module_ablation}

Detailed task-wise results for the recovery module ablation are provided in Table~\ref{tab:recovery_module_ablation_qwen3_8b}. 
The table compares different recovery strategies on Qwen3-8B under 40\% and 60\% pruning ratios. 
All methods use the same pruned layer groups selected by \method, and only the recovery module is changed.

We compare four settings: no recovery module, Linear Patch, \method~(uniform), and \method. 
The no-module setting evaluates the pruned model without any additional restoration. 
Linear Patch uses the recovery module proposed in the original LinearPatch paper at each pruning interface.
\method~(uniform) uses the proposed recovery module but assigns the same rank to every module. 
In contrast, \method~adaptively allocates the rank budget across pruning locations according to the layer importance score.

We further evaluate adaptive rank allocation on
LLaMA2-13B at 20\% pruning.
As shown in Table~\ref{tab:rank_allocation_llama13b},
adaptive allocation slightly outperforms uniform
allocation, improving average accuracy by 0.34
percentage points. At 40\% pruning, the selected
layers form a single contiguous group, making
adaptive and uniform rank allocation equivalent.

\subsection{Component-wise Ablation Study}
\label{app:component_ablation}

We conduct component-wise ablation experiments on
Qwen3-8B at a 40\% pruning ratio to evaluate the
contributions of non-linearity, adaptive rank
allocation, and residual learning. We use 500 recovery-training
sequences and evaluate
on three benchmarks.

As shown in Table~\ref{tab:component_ablation},
the results confirm that each component contributes
to the overall restoration performance of \method.

\begin{table*}[t]
\centering
\fontsize{6.5pt}{7.5pt}\selectfont
\setlength{\tabcolsep}{2pt}
\renewcommand{\arraystretch}{1.25}

\providecommand{\FullGapValue}[2]{}
\renewcommand{\FullGapValue}[2]{%
\ensuremath{#1 \pm #2}}

\providecommand{\FullGapBest}[2]{}
\renewcommand{\FullGapBest}[2]{%
\ensuremath{\mathbf{#1} \pm #2}}

\providecommand{\FullGapSecond}[2]{}
\renewcommand{\FullGapSecond}[2]{%
\ensuremath{\underline{#1} \pm #2}}

\begin{tabularx}{\textwidth}{
l|
*{3}{>{\centering\arraybackslash}X}|
*{3}{>{\centering\arraybackslash}X}|
*{3}{>{\centering\arraybackslash}X}
}
\Xhline{1.1pt}

\multirow{2}{*}{\textbf{Method}}
& \multicolumn{3}{c|}{\textbf{LLaMA2-7B}}
& \multicolumn{3}{c|}{\textbf{LLaMA2-13B}}
& \multicolumn{3}{c}{\textbf{Qwen3-8B}} \\
\cline{2-10}

& \textbf{20\%}
& \textbf{40\%}
& \textbf{60\%}
& \textbf{20\%}
& \textbf{40\%}
& \textbf{60\%}
& \textbf{20\%}
& \textbf{40\%}
& \textbf{60\%} \\
\hline

SLEB
& \FullGapValue{3.15}{3.18}
& \FullGapValue{4.03}{4.11}
& \FullGapValue{3.81}{4.01}
& \FullGapValue{6.21}{6.34}
& \FullGapValue{4.74}{6.87}
& \FullGapValue{1.98}{2.08}
& \FullGapValue{21.85}{12.58}
& \FullGapValue{9.04}{5.38}
& \FullGapValue{2.11}{1.80} \\

Shortened LLaMA
& \FullGapBest{1.73}{2.18}
& \FullGapSecond{3.19}{3.34}
& \FullGapSecond{1.49}{1.32}
& \FullGapValue{3.81}{2.72}
& \FullGapBest{2.61}{1.93}
& \FullGapValue{1.25}{0.90}
& \FullGapValue{4.47}{2.32}
& \FullGapValue{3.79}{3.75}
& \FullGapValue{2.72}{2.46} \\

LLM-Streamline
& \FullGapSecond{1.97}{2.22}
& \FullGapSecond{3.19}{3.34}
& \FullGapValue{3.81}{4.01}
& \FullGapValue{1.39}{0.84}
& \FullGapSecond{3.30}{2.64}
& \FullGapValue{3.91}{1.63}
& \FullGapValue{7.95}{7.76}
& \FullGapValue{5.79}{4.00}
& \FullGapValue{2.04}{0.86} \\

Linear Patch
& \FullGapBest{1.73}{2.18}
& \FullGapBest{1.02}{1.70}
& \FullGapValue{3.81}{4.01}
& \FullGapValue{1.39}{0.84}
& \FullGapBest{2.61}{1.93}
& \FullGapSecond{0.90}{0.82}
& \FullGapValue{4.78}{2.96}
& \FullGapValue{5.70}{4.10}
& \FullGapValue{1.80}{1.58} \\

Magnitude (Ours)
& \FullGapBest{1.73}{2.18}
& \FullGapBest{1.02}{1.70}
& \FullGapValue{1.86}{2.55}
& \FullGapBest{0.78}{0.52}
& \FullGapValue{6.17}{3.15}
& \FullGapSecond{0.90}{0.82}
& \FullGapSecond{1.85}{1.88}
& \FullGapBest{1.21}{1.20}
& \FullGapBest{0.69}{0.76} \\

\rowcolor{orange!12}
\textbf{\method}
& \FullGapBest{1.73}{2.18}
& \FullGapBest{1.02}{1.70}
& \FullGapBest{0.84}{0.99}
& \FullGapSecond{0.86}{0.96}
& \FullGapBest{2.61}{1.93}
& \FullGapBest{0.45}{0.46}
& \FullGapBest{0.35}{0.59}
& \FullGapSecond{2.25}{3.88}
& \FullGapSecond{1.15}{0.99} \\

\Xhline{1.1pt}
\end{tabularx}

\caption{
Benchmark-wise accuracy gaps to the best-performing
layer selection method across 20\%, 40\%, and 60\%
pruning ratios. Results are reported as mean
$\pm$ standard deviation across eight downstream
benchmarks in percentage points (lower is better).
}
\label{tab:robustness_gap_full}
\end{table*}

\begin{table*}[t]
\centering
\scriptsize
\setlength{\tabcolsep}{3pt}
\renewcommand{\arraystretch}{1.15}

\providecommand{\AccHeader}[1]{}
\renewcommand{\AccHeader}[1]{%
\makecell[c]{\rule{0pt}{3.2ex}\textbf{#1}}}

\providecommand{\RatioHeader}{}
\renewcommand{\RatioHeader}{%
\raisebox{-0.45ex}{%
\makecell[c]{\textbf{Ratio} \\[-1pt]
\((\mathbf{L_p}/\mathbf{L_t})\)}}}

\providecommand{\RatioCell}[2]{}
\renewcommand{\RatioCell}[2]{%
\makecell[c]{\rule{0pt}{3.4ex}#1 \\[-1pt] (#2)}}

\providecommand{\ZeroRatioCell}{}
\renewcommand{\ZeroRatioCell}{%
\raisebox{-0.45ex}{\makecell[c]{0\%}}}

\resizebox{\textwidth}{!}{%
\begin{tabular}{c|c|c|cccccccccccc>{\columncolor{gray!12}}c}
\Xhline{1.1pt}

\AccHeader{Model}
& \RatioHeader
& \AccHeader{Metric}
& \AccHeader{PIQA}
& \AccHeader{WG}
& \AccHeader{HeSw}
& \AccHeader{ARC-e}
& \AccHeader{ARC-c}
& \AccHeader{RACE}
& \AccHeader{WSC}
& \AccHeader{BoolQ}
& \AccHeader{RTE}
& \AccHeader{OBQA}
& \AccHeader{MMLU}
& \AccHeader{CoPA}
& \AccHeader{Avg.} \\
\hline

\multirow{22}{*}{\rotatebox{90}{Qwen3-8B}}
& \ZeroRatioCell
& Dense
& 77.69 & 67.72 & 74.92 & 80.89 & 56.40
& 41.15 & 83.15 & 86.54 & 78.34
& 41.40 & 72.96 & 85.00 & 70.51 \\

\hhline{~|---------------}

& \multirow{7}{*}{\RatioCell{20\%}{7/36}}
& Taylor
& 50.92 & 49.17 & 26.22 & 25.97 & 25.85
& 21.72 & 45.42 & 37.95 & 54.87
& 28.60 & 24.40 & 59.00 & 37.51 \\

&
& PPL
& \textbf{74.05} & 59.75 & \textbf{58.97}
& \textbf{68.56} & \textbf{41.47}
& 36.27 & \textbf{76.19} & 57.80
& 64.26 & \textbf{36.00} & 48.85
& \textbf{77.00} & 58.26 \\

&
& Cos.
& 61.92 & 59.98 & 51.04 & 48.70 & 33.62
& 31.96 & 68.13 & \underline{73.46}
& 61.37 & 30.80 & \underline{71.82}
& 69.00 & 55.15 \\

&
& Mag.
& 68.66 & 59.43 & 55.33 & 59.97
& \underline{38.74}
& \textbf{37.03} & 70.70 & 60.37
& \textbf{80.14} & \underline{34.40}
& 69.57 & \underline{73.00}
& \underline{58.95} \\

&
& Majority (Eq.~\ref{eq:majority})
& 63.49 & \underline{60.54} & 53.16
& 50.13 & 37.20 & 33.68 & 66.67
& 65.87 & \underline{79.42}
& 29.80 & \textbf{72.38}
& 69.00 & 56.78 \\

&
& Veto (Eq.~\ref{eq:veto})
& \textbf{74.05} & 59.75 & \textbf{58.97}
& \textbf{68.56} & \textbf{41.47}
& 36.27 & \textbf{76.19} & 57.80
& 64.26 & \textbf{36.00} & 48.85
& \textbf{77.00} & 58.26 \\

&
& \cellcolor{orange!12}\textbf{Heuristic (Eq.~\ref{eq:ens})}
& \cellcolor{orange!12}\underline{69.31}
& \cellcolor{orange!12}\textbf{62.51}
& \cellcolor{orange!12}\underline{58.77}
& \cellcolor{orange!12}\underline{63.80}
& \cellcolor{orange!12}38.65
& \cellcolor{orange!12}\underline{36.46}
& \cellcolor{orange!12}\underline{72.16}
& \cellcolor{orange!12}\textbf{76.27}
& \cellcolor{orange!12}75.81
& \cellcolor{orange!12}32.40
& \cellcolor{orange!12}69.09
& \cellcolor{orange!12}72.00
& \textbf{60.60} \\

\hhline{~|---------------}

& \multirow{7}{*}{\RatioCell{40\%}{14/36}}
& Taylor
& 51.96 & 47.67 & 26.27 & 26.85
& 26.11 & 21.15 & 49.45
& 39.85 & 51.62 & 29.20
& 24.78 & 55.00 & 37.49 \\

&
& PPL
& \textbf{63.82} & 51.70 & 40.32
& \textbf{46.72} & 29.18
& 27.85 & \textbf{59.71}
& 41.04 & 52.71 & 29.80
& 26.47 & 63.00 & 44.36 \\

&
& Cos.
& 61.15 & 53.67 & 44.13 & 38.72
& 29.10 & 27.46 & 53.48
& \textbf{63.67} & \textbf{59.57}
& 28.60 & 29.87 & 54.00 & 45.29 \\

&
& Mag.
& 62.62 & \underline{54.30} & 43.98
& 40.66 & \textbf{31.48}
& 26.12 & 54.95 & 46.70
& 57.40 & 28.40
& \underline{34.83}
& \underline{67.00} & 45.70 \\

&
& Majority (Eq.~\ref{eq:majority})
& 58.16 & 49.49 & 34.79
& 40.32 & 25.51 & 25.26
& 54.95 & 43.70 & 48.01
& 26.60 & 23.98 & 59.00 & 40.81 \\

&
& Veto (Eq.~\ref{eq:veto})
& 62.35 & \textbf{55.25} & \textbf{51.82}
& 38.97 & \underline{30.38}
& \underline{28.13}
& \underline{57.14}
& \underline{61.71}
& 53.07 & \underline{30.20}
& 29.03 & \textbf{71.00}
& \textbf{47.42} \\

&
& \cellcolor{orange!12}\textbf{Heuristic (Eq.~\ref{eq:ens})}
& \cellcolor{orange!12}\underline{63.11}
& \cellcolor{orange!12}53.75
& \cellcolor{orange!12}\underline{44.68}
& \cellcolor{orange!12}\underline{42.63}
& \cellcolor{orange!12}29.61
& \cellcolor{orange!12}\textbf{29.09}
& \cellcolor{orange!12}55.31
& \cellcolor{orange!12}39.30
& \cellcolor{orange!12}\underline{58.84}
& \cellcolor{orange!12}\textbf{32.40}
& \cellcolor{orange!12}\textbf{39.26}
& \cellcolor{orange!12}63.00
& \underline{45.92} \\

\hhline{~|---------------}

& \multirow{7}{*}{\RatioCell{60\%}{22/36}}
& Taylor
& 52.07 & \textbf{51.46} & 25.71
& 25.34 & 27.30 & 20.67
& \underline{50.55}
& 53.52 & 46.21 & 26.80
& 24.23 & 55.00 & 38.24 \\

&
& PPL
& 51.47 & \underline{50.43}
& 27.25 & \textbf{30.05}
& 24.06 & 22.20 & 48.72
& 38.26 & 50.54 & 26.80
& \underline{25.12}
& 51.00 & 37.16 \\

&
& Cos.
& \underline{52.72} & 50.04 & 27.66
& 24.45 & \underline{27.39}
& \underline{22.30}
& 49.82 & \textbf{62.11}
& 47.29 & 28.00 & 25.10
& 59.00 & 39.66 \\

&
& Mag.
& 52.45 & 50.28
& \underline{28.65}
& 27.99 & 25.77 & 21.82
& \textbf{50.92}
& 51.44 & \textbf{57.04}
& \textbf{29.60}
& 24.60 & \underline{60.00}
& \underline{40.05} \\

&
& Majority (Eq.~\ref{eq:majority})
& 51.74 & 48.62 & 27.02
& 24.45 & 25.60 & 20.96
& 49.45 & 47.68 & 54.87
& 27.80 & 24.88
& \textbf{61.00} & 38.67 \\

&
& Veto (Eq.~\ref{eq:veto})
& 51.41 & 49.09 & 27.59
& 24.79 & 26.02 & 21.53
& 48.72 & \underline{57.52}
& 54.87 & 26.80
& \textbf{25.49}
& 52.00 & 38.82 \\

&
& \cellcolor{orange!12}\textbf{Heuristic (Eq.~\ref{eq:ens})}
& \cellcolor{orange!12}\textbf{56.20}
& \cellcolor{orange!12}48.54
& \cellcolor{orange!12}\textbf{30.32}
& \cellcolor{orange!12}\underline{28.62}
& \cellcolor{orange!12}\textbf{27.73}
& \cellcolor{orange!12}\textbf{23.54}
& \cellcolor{orange!12}\textbf{50.92}
& \cellcolor{orange!12}54.95
& \cellcolor{orange!12}\underline{55.23}
& \cellcolor{orange!12}\underline{28.40}
& \cellcolor{orange!12}23.91
& \cellcolor{orange!12}53.00
& \textbf{40.11} \\

\Xhline{1.1pt}
\end{tabular}%
}

\caption{
Task-wise post-pruning accuracy comparison of
individual and aggregated layer-selection metrics
on Qwen3-8B. Avg. denotes the average accuracy
across all  reported downstream tasks.
$L_p$ and $L_t$ denote the numbers of pruned and
total layers, respectively.
}
\label{tab:metric_taskwise_qwen3_8b}
\end{table*}

\begin{table*}[t]
\centering
\fontsize{6.5pt}{7.2pt}\selectfont
\setlength{\tabcolsep}{3.0pt}
\renewcommand{\arraystretch}{1.5}

\newcommand{\AccHeader}[1]{\makecell[c]{\rule{0pt}{3.2ex}\textbf{#1}}}
\newcommand{\RatioHeader}{\raisebox{-0.45ex}{\makecell[c]{\textbf{Ratio} \\[-1pt] \((\mathbf{L_p}/\mathbf{L_t})\)}}}
\newcommand{\RatioCell}[2]{\makecell[c]{\rule{0pt}{3.4ex}#1 \\[-1pt] (#2)}}
\newcommand{\NAacc}{-- & -- & -- & -- & -- & -- & -- & -- & --}

\newcommand{\ModuleCellsForty}{%
\multicolumn{1}{c|}{\cellcolor{orange!12}\textbf{\method}}
& \cellcolor{orange!12}$\times$1 (4M)
& \cellcolor{orange!12}\underline{64.80}
& \cellcolor{orange!12}57.30
& \cellcolor{orange!12}\underline{52.89}
& \cellcolor{orange!12}\textbf{33.11}
& \cellcolor{orange!12}\textbf{72.53}
& \cellcolor{orange!12}\underline{31.80}
& \cellcolor{orange!12}\underline{55.75}
& \cellcolor{orange!12}\underline{72.00}
& \underline{55.02}}

\newcommand{\ModuleCellsSixty}{%
\multicolumn{1}{c|}{\cellcolor{orange!12}\textbf{\method}}
& \cellcolor{orange!12}$\times$1 (5M)
& \cellcolor{orange!12}\underline{56.47}
& \cellcolor{orange!12}\textbf{51.85}
& \cellcolor{orange!12}\underline{34.88}
& \cellcolor{orange!12}\underline{24.98}
& \cellcolor{orange!12}\textbf{60.44}
& \cellcolor{orange!12}28.80
& \cellcolor{orange!12}23.05
& \cellcolor{orange!12}\underline{59.00}
& \underline{42.43}}

\resizebox{0.92\textwidth}{!}{%
\fontsize{5.8pt}{6.4pt}\selectfont
\begin{tabular}{c|c|c|cccccccc>{\columncolor{gray!12}}c}
\Xhline{1.1pt}
\RatioHeader
& \textbf{Recovery Module}
& \textbf{\#Params}
& \AccHeader{PIQA}
& \AccHeader{WG}
& \AccHeader{HeSw}
& \AccHeader{RACE}
& \AccHeader{WSC}
& \AccHeader{OBQA}
& \AccHeader{MMLU}
& \AccHeader{CoPA}
& \AccHeader{Avg.} \\
\hline

\multirow{4}{*}{\RatioCell{40\%}{14/36}}
& No Module         & 0              & 62.51 & 53.28 & 47.27 & 27.46 & 52.75 & 31.20 & 34.38 & 55.00 & 45.48 \\
& Linear Patch      & $\times$17 (67M) & \textbf{67.08} & \textbf{58.80} & \textbf{55.18} & 32.92 & \underline{71.43} & \textbf{32.00} & 49.81 & \textbf{75.00} & \textbf{55.28} \\
& \method~(uniform) & $\times$1 (4M)  & 64.53 & \underline{58.72} & 52.53 & \underline{33.01} & \underline{71.43} & 31.00 & \textbf{56.02} & 68.00 & 54.41 \\
& \ModuleCellsForty \\
\hline

\multirow{4}{*}{\RatioCell{60\%}{22/36}}
& No Module         & 0              & 52.72 & 50.04 & 27.60 & 22.30 & 49.82 & 28.00 & \textbf{25.10} & \underline{59.00} & 39.33 \\
& Linear Patch      & $\times$7 (34M) & 56.37 & \underline{51.78} & \textbf{37.69} & \textbf{25.55} & \underline{58.24} & \textbf{32.40} & \underline{23.50} & \textbf{60.00} & \textbf{43.19} \\
& \method~(uniform) & $\times$1 (5M)  & \textbf{57.89} & 50.28 & 34.05 & 24.50 & 57.88 & \underline{30.60} & 22.92 & \textbf{60.00} & 42.27 \\
& \ModuleCellsSixty \\
\Xhline{1.1pt}

\end{tabular}%
}
\caption{Ablation study of recovery modules on Qwen3-8B. \method~(uniform) applies the same rank to each module. $L_p$ and $L_t$ denote the numbers of pruned and total layers, respectively.}
\label{tab:recovery_module_ablation_qwen3_8b}
\end{table*}

\subsection{Layer Selection-Restoration Cross-Ablation}
\label{app:cross_ablation}

We conduct a cross-ablation study to evaluate
the contributions of layer selection and restoration.
We compare layers selected by Linear Patch and
\method\ Score, with and without the \method\
restoration module, across four benchmarks:
WinoGrande, HellaSwag, RACE, and WSC273.

As shown in Table~\ref{tab:cross_ablation},
\method\ Score achieves higher accuracy than
Linear Patch both before and after restoration,
with a larger performance gap after restoration.

\section{Sensitivity and Robustness Analysis}
\label{app:sensitivity}

\paragraph{Proxy Task Selection.}
To examine sensitivity to the proxy task used for
metric reliability estimation, we additionally
evaluate WSC273 instead of CoPA on Qwen3-8B.
As shown in Table~\ref{tab:proxy_task_ablation},
both proxy tasks yield identical selected layers
across 20\%, 40\%, and 60\% pruning ratios.

\paragraph{Softmax Temperature.}
We analyze the sensitivity of layer selection to
the softmax temperature $T$ in Eq.~\eqref{eq:appendix_metric_weight}.
As shown in Table~\ref{tab:temperature_selection},
varying $T$ generally results in identical or
neighboring layers being selected.
Table~\ref{tab:temperature_performance} further
shows limited variation in post-pruning accuracy
across the evaluated temperature settings.

\paragraph{Mixing Coefficient.}
We evaluate the sensitivity to the mixing
coefficient $\lambda$ using values of
0.3, 0.5, and 0.7 on Qwen3-8B at 40\% pruning.
The restoration modules are trained using
500 sequences.
As shown in Table~\ref{tab:lambda_sensitivity},
the average accuracy remains relatively stable
across the evaluated values of $\lambda$.

\begin{table*}[t]
\centering
\fontsize{7pt}{8.5pt}\selectfont
\setlength{\tabcolsep}{4pt}
\renewcommand{\arraystretch}{1.35}

\begin{tabularx}{0.94\textwidth}{
@{}
>{\centering\arraybackslash}c|
>{\centering\arraybackslash}m{0.075\textwidth}|
*{5}{>{\centering\arraybackslash}X}
>{\columncolor{gray!12}[\tabcolsep][0pt]
  \centering\arraybackslash}X
@{}
}
\Xhline{1.1pt}

\textbf{Model}
& \textbf{Ratio}
& \textbf{PIQA}
& \textbf{WG}
& \textbf{RACE}
& \textbf{WSC}
& \textbf{OBQA}
& \textbf{Avg.} \\
\hline

\multirow{2}{*}{LLaMA2-7B}
& 40\%
& $57.78 \pm 0.19$
& $59.88 \pm 1.14$
& $29.19 \pm 0.33$
& $68.98 \pm 0.21$
& $31.67 \pm 0.58$
& $49.50 \pm 0.27$ \\

& 60\%
& $52.83 \pm 0.09$
& $49.85 \pm 0.18$
& $25.30 \pm 0.22$
& $51.65 \pm 0.00$
& $27.13 \pm 0.58$
& $41.35 \pm 0.10$ \\

\hline

\multirow{2}{*}{Qwen3-8B}
& 40\%
& $61.35 \pm 2.01$
& $52.54 \pm 1.28$
& $27.11 \pm 0.61$
& $52.99 \pm 0.42$
& $30.60 \pm 1.04$
& $44.92 \pm 0.90$ \\

& 60\%
& $52.72 \pm 0.00$
& $50.04 \pm 0.00$
& $22.30 \pm 0.00$
& $49.82 \pm 0.00$
& $28.00 \pm 0.00$
& $40.58 \pm 0.00$ \\

\Xhline{1.1pt}
\end{tabularx}

\caption{
Sensitivity of post-pruning accuracy to softmax
temperature $T$ on LLaMA2-7B and Qwen3-8B.
Results are reported as mean $\pm$ standard deviation
across the evaluated temperature settings.
Avg. denotes the average accuracy across the
five benchmarks.
}
\label{tab:temperature_performance}
\end{table*}

\begin{table}[t]
\centering
\fontsize{7.5pt}{9pt}\selectfont
\setlength{\tabcolsep}{3pt}
\renewcommand{\arraystretch}{1.30}

\begin{tabularx}{\columnwidth}{
>{\hsize=1.8\hsize\linewidth=\hsize
  \raggedright\arraybackslash}X|
>{\hsize=0.84\hsize\linewidth=\hsize
  \centering\arraybackslash}X
>{\hsize=0.84\hsize\linewidth=\hsize
  \centering\arraybackslash}X
>{\hsize=0.84\hsize\linewidth=\hsize
  \centering\arraybackslash}X
>{\hsize=0.84\hsize\linewidth=\hsize
  \centering\arraybackslash}X
>{\hsize=0.84\hsize\linewidth=\hsize
  \columncolor{gray!12}\centering\arraybackslash}X
}
\Xhline{1.1pt}

\textbf{Rank Allocation}
& \textbf{WG}
& \textbf{HeSw}
& \textbf{RACE}
& \textbf{WSC}
& \textbf{Avg.} \\
\hline

Uniform
& 71.90
& 74.36
& 40.10
& 83.88
& 67.56 \\

Adaptive
& \textbf{72.45}
& \textbf{74.41}
& \textbf{40.48}
& \textbf{84.25}
& \textbf{67.90} \\

\Xhline{1.1pt}
\end{tabularx}

\caption{
Comparison of uniform and adaptive rank allocation
on LLaMA2-13B at 20\% pruning.
Avg. denotes the average accuracy across
the four benchmarks.
}
\label{tab:rank_allocation_llama13b}
\end{table}

\begin{table}[t]
\centering
\fontsize{7.5pt}{9pt}\selectfont
\setlength{\tabcolsep}{3pt}
\renewcommand{\arraystretch}{1.30}

\begin{tabularx}{\columnwidth}{
>{\hsize=2.0\hsize\linewidth=\hsize\raggedright\arraybackslash}X|
>{\hsize=0.75\hsize\linewidth=\hsize\centering\arraybackslash}X
>{\hsize=0.75\hsize\linewidth=\hsize\centering\arraybackslash}X
>{\hsize=0.75\hsize\linewidth=\hsize\centering\arraybackslash}X
>{\hsize=0.75\hsize\linewidth=\hsize\columncolor{gray!12}\centering\arraybackslash}X
}
\Xhline{1.1pt}
\textbf{Method}
& \textbf{WG}
& \textbf{HeSw}
& \textbf{WSC}
& \textbf{Avg.} \\
\hline

w/o All Components
& 49.96 & 26.31 & 50.92 & 42.40 \\

w/o Non-linearity
& 59.35
& 51.45
& 69.96
& 60.25 \\

w/o Adaptive
& 59.51
& 50.18
& 71.79
& 60.49 \\

w/o Residual
& 50.43
& 26.30
& 53.11
& 43.28 \\

\textbf{\method}
& 59.04
& 51.45
& 72.53
& 61.01 \\

\Xhline{1.1pt}
\end{tabularx}

\caption{
Component-wise ablation study of the \method\
restoration module on Qwen3-8B at 40\% pruning,
using 500 recovery-training sequences.
WG, HeSw, and WSC denote WinoGrande, HellaSwag,
and WSC273, respectively.
}
\label{tab:component_ablation}
\end{table}

\begin{table}[t]
\centering
\fontsize{7.5pt}{9pt}\selectfont
\setlength{\tabcolsep}{5pt}
\renewcommand{\arraystretch}{1.30}

\begin{tabular*}{\columnwidth}{
@{\extracolsep{\fill}}
p{0.3\columnwidth}|cc
@{}
}
\Xhline{1.1pt}
\textbf{Layer Selection}
& \textbf{No Restoration}
& \textbf{\method\ Restoration} \\
\hline

Linear Patch
& 41.31
& 46.88 \\

\textbf{\method\ Score}
& \textbf{45.19}
& \textbf{53.46} \\

\Xhline{1.1pt}
\end{tabular*}

\caption{
Cross-ablation of layer selection and restoration. Results report average accuracy across WinoGrande,
HellaSwag, RACE, and WSC273.
}
\label{tab:cross_ablation}
\end{table}

\begin{table}[t]
\centering
\fontsize{7.5pt}{9pt}\selectfont
\setlength{\tabcolsep}{3pt}
\renewcommand{\arraystretch}{1.30}

\begin{tabularx}{\columnwidth}{
c|c|>{\raggedright\arraybackslash}X
}
\Xhline{1.1pt}
\textbf{Ratio}
& \textbf{Proxy Task}
& \textbf{Selected Layers} \\
\hline

\multirow{2}{*}{20\%}
& CoPA
& $[2,3), [20,21), [25,28), [31,33)$ \\

& WSC273
& $[2,3), [20,21), [25,28), [31,33)$ \\

\multirow{2}{*}{40\%}
& CoPA
& $[2,3), [17,19), [20,22), [25,34)$ \\

& WSC273
& $[2,3), [17,19), [20,22), [25,34)$ \\

\multirow{2}{*}{60\%}
& CoPA
& $[2,3), [14,35)$ \\

& WSC273
& $[2,3), [14,35)$ \\

\Xhline{1.1pt}
\end{tabularx}

\caption{
Proxy-task sensitivity analysis of \method\ Score
on Qwen3-8B. Both CoPA and WSC273 yield identical
selected layers across pruning ratios.
Layer intervals are represented as $[a,b)$.
}
\label{tab:proxy_task_ablation}
\end{table}

\begin{table}[t]
\centering
\fontsize{7pt}{8.5pt}\selectfont
\setlength{\tabcolsep}{3pt}
\renewcommand{\arraystretch}{1.30}

\begin{tabularx}{\columnwidth}{
c|
>{\centering\arraybackslash}m{0.12\columnwidth}|
>{\centering\arraybackslash}m{0.10\columnwidth}|
>{\raggedright\arraybackslash}X
}
\Xhline{1.1pt}
\textbf{Model}
& \textbf{Ratio}
& \textbf{$T$}
& \textbf{Selected Layers} \\
\hline

\multirow{4}{*}{LLaMA2-7B}
& \multirow{2}{*}{40\%}
& 2
& $[18,31)$ \\

&
& 4--6
& $[17,20), [21,31)$ \\

& \multirow{2}{*}{60\%}
& 2--4
& $[12,31)$ \\

&
& 6
& $[11,15), [16,31)$ \\

\hline

\multirow{3}{*}{Qwen3-8B}
& \multirow{2}{*}{40\%}
& 2--4
& $[2,3), [17,19), [20,22), [25,34)$ \\

&
& 6
& $[2,3), [16,19), [20,22), [25,33)$ \\

& 60\%
& 2--6
& $[2,3), [14,35)$ \\

\Xhline{1.1pt}
\end{tabularx}

\caption{
Sensitivity of layer selection to softmax temperature
$T$ on LLaMA2-7B and Qwen3-8B.
Selected layer intervals are represented as $[a,b)$.
}
\label{tab:temperature_selection}
\end{table}

\begin{table}[t]
\centering
\fontsize{7.5pt}{9pt}\selectfont
\setlength{\tabcolsep}{4pt}
\renewcommand{\arraystretch}{1.35}

\resizebox{\columnwidth}{!}{%
\begin{tabular}{cccc>{\columncolor{gray!12}}c}
\Xhline{1.1pt}

\textbf{WG}
& \textbf{HeSw}
& \textbf{RACE}
& \textbf{WSC}
& \textbf{Avg.} \\
\hline

$58.70 \pm 0.32$
& $50.79 \pm 0.57$
& $31.32 \pm 0.45$
& $73.38 \pm 0.76$
& $53.55 \pm 0.08$ \\

\Xhline{1.1pt}
\end{tabular}%
}

\caption{
Sensitivity to mixing coefficient $\lambda$ on
Qwen3-8B at 40\% pruning.
Results are reported as mean $\pm$ standard deviation
across $\lambda \in \{0.3, 0.5, 0.7\}$,
using 500 recovery-training sequences.
}
\label{tab:lambda_sensitivity}
\end{table}

\end{document}